\documentclass{article}

\usepackage[dblblindworkshop, final]{neurips_2026}
\workshoptitle{PTA: From Pretrained Representations to Acting Agents}

\usepackage[utf8]{inputenc} 
\usepackage[T1]{fontenc}    
\usepackage{amsmath}        
\usepackage{graphicx}       
\usepackage{subcaption}
\graphicspath{{./}{figures/}{report_new/}{report_new/figures/}}
\usepackage{float}          
\usepackage{hyperref}       
\usepackage{longtable} 
\usepackage{array}
\hypersetup{breaklinks=true}
\usepackage[final]{changes}
\usepackage{xcolor}

\makeatletter
\@namedef{Changes@AuthorColor}{red} 
\makeatother
\newcommand{\acOrigCitet}{}\newcommand{\acOrigCitep}{}\newcommand{\acOrigCite}{}
\AtBeginDocument{%
  \let\acOrigCitet\citet \let\acOrigCitep\citep \let\acOrigCite\cite
  \renewcommand{\citet}[1]{\mbox{\acOrigCitet{#1}}}%
  \renewcommand{\citep}[1]{\mbox{\acOrigCitep{#1}}}%
  \renewcommand{\cite}[1]{\mbox{\acOrigCite{#1}}}%
}
\usepackage{caption}        
\usepackage{cleveref}       
\usepackage{url}            
\usepackage{booktabs}       
\usepackage{amsfonts}       
\usepackage{nicefrac}       
\usepackage{microtype}      
\usepackage{xcolor}         
\usepackage{enumitem}       

\title{
Decodable, Not Transferable: \\ Latent Actions Across Worlds}

\author{%
  \textbf{Alessio Colombo \quad
  May Lee\thanks{Equal contribution.} \quad
  Elyanne Oey$^{*}$ \quad
  Isabelle A. Kampono$^{*}$} \\[0.4em]
  \textbf{Stipe Frkovic \quad Dheeraj Varghese \quad Cees G. M. Snoek} \\[0.6em]
  University of Amsterdam \\[0.4em]
  {\small Correspondence: \texttt{alessio.colombo@student.uva.nl}}
}

\begin{document}

\maketitle

\begin{abstract}

Latent action models aim to make unlabeled video useful for learning controllable world models by inferring latent actions from visual transitions.  For these latents to serve as reusable action representations, however, their semantics must remain consistent across changes in visual context and environment. We ask what action-related structure can be identified in pretrained latent action model representations, and whether this structure can support action prediction in known and unknown environments. We answer it as three nested questions: (i) how is action information (controller labels) \emph{encoded} in the latents, (ii) is it \emph{decodable} into actions inside a seen environment, and (iii) does the same decoder \emph{transfer} to an environment never seen during probe fitting? We evaluate two recent latent action models, AdaWorld and Olaf-World, on a 193-game Stable Retro corpus and a subset of Open Pixels2Play. 
%
We find that action labels can be predicted from the latents, but the signal is weakly linearly separable and entangled with game-related variation. There is a substantial drop in action prediction performance on unseen environments compared to known environments, mostly for nonlinear probes.
Moreover, a generic video tokenizer carries the strongest \emph{within-game} action signal of any representation we test, suggesting that such decodability may reflect generic visual dynamics rather than an action-specific inductive bias of latent action models.

\end{abstract}

\section{Introduction}
World models learn predictive representations of environment dynamics, enabling agents to plan and act by simulating future states internally~\citep{worldmodels,hafner2019learninglatentdynamicsplanning}
. In interactive settings such as game playing, robotic control, and embodied navigation, these models must additionally account for the actions taken by the agent: given a current state and an action, the model should predict the resulting next state. Most existing world models assume access to action labels provided by the environment~\citep{iris,dreamerv3}. This assumption limits their ability to exploit the vast amount of video data for which no corresponding action annotations are available.

Latent action models (LAMs) address this limitation by learning an action space directly from unlabeled video. Rather than conditioning dynamics on externally provided actions, they infer a compact latent variable from consecutive observations and use it to model the transition between them. Genie~\citep{genie} demonstrated this approach for interactive world modeling, and subsequent methods including LAPA~\citep{lapa}, AdaWorld~\citep{adaworld}, and Olaf-World~\citep{olaf} have further developed the architecture and training procedure. Beyond providing a conditioning signal for prediction, these learned latents are often interpreted as capturing action-like structure: reusable primitives corresponding to the underlying changes induced by an agent. \textit{But what do these latent actions actually represent?} Ideally, a latent action should represent the action responsible for a transition consistently. In particular, if the representation recovers atomic actions, then the identity of an action should remain recognizable across different states and environments. For example, a representation of ``move left'' should not acquire an entirely different meaning simply because the character, background, camera configuration, or game has changed.

Recent work complicates the interpretation of latent actions as action primitives, showing that learned latents can encode properties of visual change and camera motion~\citep{wild,learn,lapose}. What remains unclear is whether the underlying action is itself represented consistently across different states and environments. We study this question in video games, where the executed action is known and can be observed repeatedly across highly varied states and environments. This provides a controlled setting for testing whether representations learned from video recover the atomic actions that generated the transitions. We evaluate AdaWorld~\citep{adaworld} and Olaf-World~\citep{olaf} on 3D game environments from a P2P subset~\citep{p2p} and on a custom dataset spanning 193 2D retro games collected with Stable Retro~\citep{stableretro}. We additionally evaluate VideoFlexTok~\citep{videoflextok} as an alternative approach.

\begin{figure}[t]
    \centering
    \includegraphics[width=0.9\linewidth]{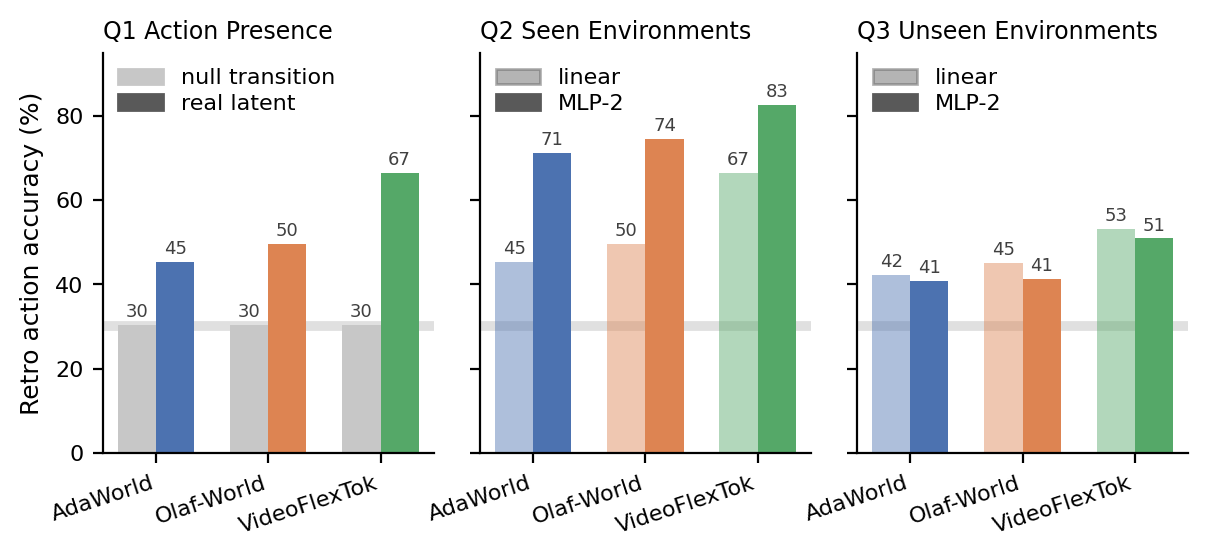}
    \caption{\textbf{Action signal exists, but not as a primitive.} We plot action accuracy for the three encoders on the Retro dataset. \textbf{Q1}: 
    Action information is present: a linear probe predicts actions better than the majority baseline for every encoder. \textbf{Q2}: Actions are decodable inside a known environment, and probe depth improves performance. \textbf{Q3}: The same weights as in \textbf{Q2}, scored on held-out games, lose everything depth bought. Gray band: majority baseline of the two test sets (29.5--31.0\%). The gains are not transferred between games by any type of probe. 
    }
    \label{fig:ladder}
\end{figure}

We evaluate the atomic-action hypothesis through three questions. Throughout, ``action information'' means information about the controller label of a transition (the button or key executed). \textbf{Q1:} How is action information encoded in the latents? \textbf{Q2:} Is it decodable into actions inside a known environment? \textbf{Q3:} Does the same decoder (probe) transfer to new environments? \Cref{fig:ladder} previews our answers to all three. Cross-environment consistency is particularly important if latent actions are to serve as reusable action primitives, but we do not find this property. To our knowledge, we provide the first systematic evaluation of whether learned latent-action representations preserve a consistent latent action mapping across a diverse collection of game environments.

\section{Evaluation Setup}
\label{sec:methods}

\subsection{Models}
\label{subsec:models}
We evaluate three models. AdaWorld and Olaf-World both learn continuous latent representations of visual transitions, but differ in how the latent action space is constrained. VideoFlexTok is a general-purpose video tokenizer that we repurpose as a latent action model. 

\textbf{AdaWorld}~\citep{adaworld} learns latent actions with a Transformer autoencoder comprising a spatiotemporal encoder and a spatial decoder. Given two frames, the encoder compresses their visual change into a 32-dimensional continuous latent, and the decoder predicts the second frame conditioned on the first frame and this latent. The model is trained with a $\beta$-VAE objective, imposing an information bottleneck on the latent action. From the released checkpoint, we extract $z_t \in \mathbb{R}^{32}$ for each frame pair at $256\times256$ resolution.

\textbf{Olaf-World}~\citep{olaf} introduces Seq$\Delta$-REPA, a sequence-level alignment objective that aligns sequence-averaged latent actions with temporal feature differences from a frozen V-JEPA~2 encoder, promoting consistent action semantics across visual contexts. Its latent action encoder is likewise a spatiotemporal Transformer, with causal temporal attention. We use the released \texttt{align} variant, which adds Seq$\Delta$-REPA to the latent-action reconstruction objective. The checkpoint is trained at $272\times480$; we extract P2P latents at this resolution and Retro latents at $256\times256$.

\textbf{VideoFlexTok}~\citep{videoflextok} resamples 3D VAE latent frames into a coarse-to-fine sequence of up to 256 tokens per latent frame. Each latent frame corresponds to 4 input frames under the VidTok VAE's temporal compression. To repurpose VideoFlexTok as a latent action model, we take the latent frame aligned with the 4 action frames and retain either the first 32 or all 256 tokens, yielding flattened representations in $\mathbb{R}^{32\times6}$ and $\mathbb{R}^{256\times6}$, respectively, at $256\times256$. We use the continuous pre-quantization FSQ vectors rather than the discrete FSQ codes, keeping the representation continuous as in AdaWorld and Olaf-World.

More details on the model architectures and checkpoint sources are collected in supplemental Appendix~\ref{app:configs}.

\subsection{Datasets}
\label{subsec:datasets}

\textbf{Retro Dataset.}
We construct a dataset from 193 retro platformer games using Stable Retro~\citep{stableretro}, a maintained fork of OpenAI's Gym Retro. For each game, we collect 20 rollouts of 4{,}000 steps using a scripted controller adapted from GenieRedux~\citep{Savov_2025_CVPR}. In each 20-frame cycle, the controller idles for 16 frames and then holds one randomly sampled action for 4 frames, making the resulting visual change easier to attribute to that action (see Limitations; \Cref{fig:retro_data}; construction details in Appendix~\ref{app:retro_corpus}). The two frames handed to an encoder are \emph{non-consecutive}, and the gap between frames depends on the class (Appendix~\ref{app:pairrule}). We retain four controller labels: \texttt{right}, \texttt{left}, \texttt{crouch}, and \texttt{jump}, yielding a four-class classification task.

\textbf{P2P Dataset.}
We further report on the Open Pixels2Play (P2P) dataset~\citep{p2p}, which consists of gameplay video from 3D platformer games with action annotations. Each frame pair carries a subset of 10 keyboard labels; because several keys can be held simultaneously, action prediction is multi-label. From the full P2P release, we use the 291 sessions captured at $640\times480$, comprising 999{,}720 frame pairs across 15 games, split 80/20 (Appendix~\ref{app:p2p_corpus}). We evaluate AdaWorld and Olaf-World on both P2P \added{and Retro}. VideoFlexTok is evaluated only on Retro, as its input format requires multi-frame clips rather than two-frame transitions.

\subsection{Experiments}
\label{subsec:analysis}

We probe for each question in turn: \textbf{Q1:} How is action information encoded in the latents? \textbf{Q2:} Is it decodable into actions inside a known environment? \textbf{Q3:} Does that decoder transfer to an environment never seen during probe fitting?

\textbf{Q1:} We perform two analyses: a) strength of action encoding and b) structure of action encodings. 

a) We train linear and MLP-$d$\footnote{Throughout, MLP-$d$ denotes a probe with $d$ hidden layers, so MLP-0 is the linear probe.} probes to predict action labels on Retro and keys on P2P from latents pooled over all games and environments, and compare them against probes trained on \emph{null} pairs, in which both frames are identical so the input carries no transition. On P2P (multi-label, 10 keys) we report exact-match accuracy, Hamming loss and per-key F1.

b) We measure action \emph{entanglement} between action classes and with games. An axis-feature Fisher discriminant ratio $F = \sigma^2_{\text{between}} / \sigma^2_{\text{within}}$ over action classes ($F \gg 1$ marks a dimension that separates actions), and inter- versus intra-action centroid distances, each against the null pairs. For the latter, over the whole Retro corpus, we take the average pairwise L2 distance between latents that share an action but differ in game and between latents that share a game but differ in action. 

Finally, we test whether \emph{independently} recoverable action information is obscured by \emph{feature superposition}: whether action information is encoded in
a distributed and non-feature-aligned form in the original latent basis. We attempt to recover linear action-relevant directions by training sparse autoencoders (SAEs)~\citep{cunningham2023sparse} with a top-$k$ sparsity loss (Appendix~\ref{app:sae_implementation}) to learn a sparse reparameterization of the latents. We repeat probing to monitor for improvements in linear separability. To test feature-level alignment directly, we score each sparse feature's Pearson correlation and Fisher discriminant against action and game labels, comparing against corresponding scores on the original encodings. In all SAE experiments, game-label analysis provides a positive control. 

\textbf{Q2:} We train two kinds of action probe on the same task. A single \emph{pooled} probe is trained on latents from all games or environments together, and evaluated on a random 80/20 within-environment split (split details in Appendix~\ref{app:split}): since every game contributes to training, this probe can partly succeed by recognizing \emph{which game} it sees, rather than reading the action alone. We separately fit \emph{per-environment} probes, one per Retro game (or P2P environment), each trained and tested only on that environment's own samples, to see how much accuracy varies from game to game (Appendix~\ref{app:per-game}).

\textbf{Q3:} 
To test whether a probe generalizes to games it has never seen, we hold out 39 of the 193 Retro games entirely, so the probe never sees a single sample from them during training. We fit one probe on 80\% of the samples from the remaining 154 games and score it two ways: \emph{within}, on the held-out 20\% of those same 154 games, and \emph{cross}, on the 39 unseen games. Because Retro's four action classes are unbalanced, we report accuracy against each test set's own majority-class baseline rather than the 25\% chance level (30.6--31.1\% within, 29.4--29.5\% cross; complete majority baselines in Appendix~\Cref{tab:splitrows}). 

\section{Q1: How is action information encoded in the latents?}
\label{subsec:present}

\textbf{Action labels can be predicted from the transition latents.}
\Cref{tab:present} compares probes trained on our latents against probes trained on \emph{null} pairs, in which both frames are identical so the input carries no transition. We observe that action accuracy falls to the majority baseline at every probe depth and for every encoder, while game accuracy is undamaged (\Cref{tab:probes}, last row).
Only the action accuracy disappears, so null-transition latents are still informative. Every encoder's real latent can predict actions well above baseline. This control shows that the label is predicted from the visual transition.
Also, game identity is decodable at
up to 99.2\% accuracy and the latents support strong visual content prediction
(\Cref{tab:probes}, Appendix~\Cref{tab:visual}), so scene information is far easier to recover than the action signal.

\begin{table}[t]

\caption{
\added{\textbf{Action signal is above the null-transition floor, but no single latent coordinate captures it.}}
The \emph{null transition} action latents are extracted from input containing no
transition, and they sit at the majority baseline at every probe depth. \emph{Fisher} is the best single coordinate's discriminant ratio
over the four classes; $F \ll 1$ everywhere means that the signal is not
axis-aligned. \emph{Action centroid distances} are the smallest and the largest
of the six pairwise L2 distances between the four class means; they are
comparable down a column but not across encoders of different dimensionality, which is
why VideoFlexTok is left out of that row. The last two rows count the principal
components carrying 99\% of the latent's variance.}

\label{tab:present}
\centering\small
\begin{tabular}{lccc}
\toprule
& AdaWorld & Olaf-World & VideoFlexTok \\
\midrule
Null transition, linear       & 30.3 & 30.4 & 30.4 \\
Null transition, MLP-1        & 30.7 & 30.4 & 29.9 \\
Null transition, MLP-2        & 30.6 & 30.6 & 29.3 \\
\addlinespace[2pt]
Real latent, linear           & 45.1 & 48.7 & \textbf{65.6} \\
\midrule
Fisher                        & 0.097 & 0.132 & 0.401 \\
Action centroid distances, min--max & 0.22--0.42 & 0.25--0.43 & --- \\
\addlinespace[2pt]
PCA components for 99\% of variance & 4 / 32 & 16 / 32 & 1218 / 1536 \\
Same for the null transition & 1 / 32 & 14 / 32 & 1180 / 1536 \\
\bottomrule
\end{tabular}
\end{table}

\begin{figure}[t]
    \centering
    \includegraphics[width=0.75\textwidth]{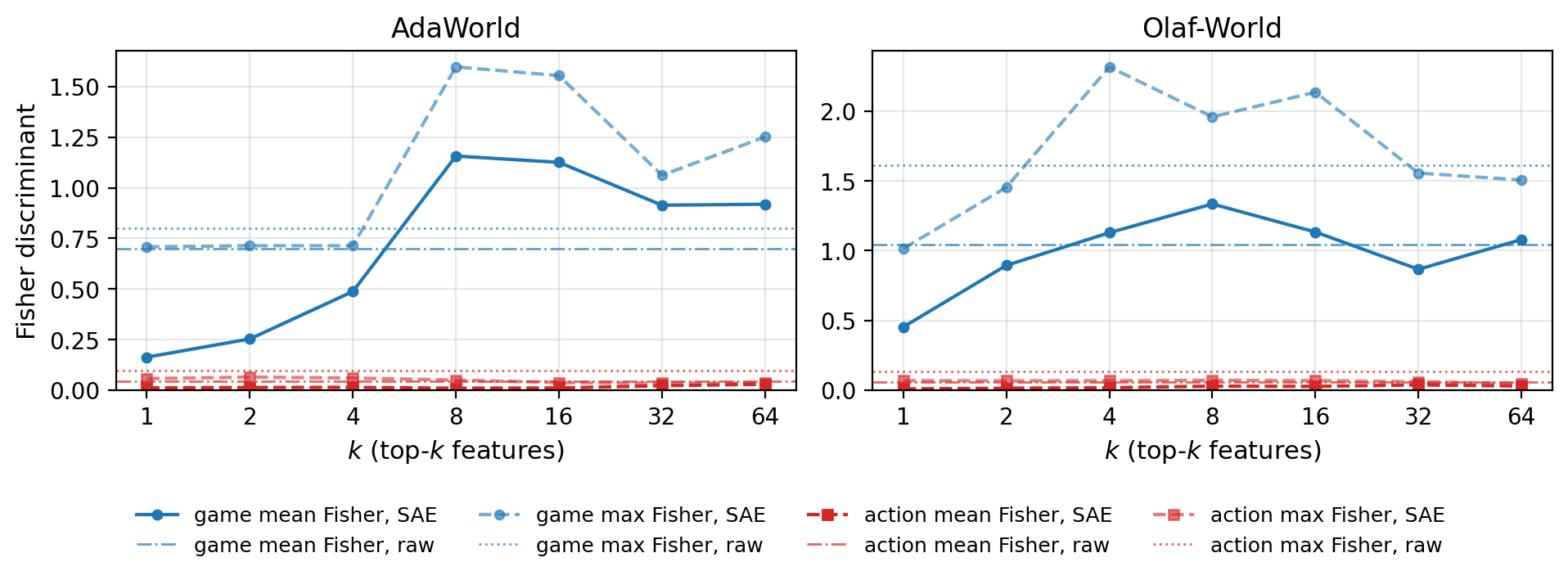}
    \caption{
    \textbf{SAEs recover per-feature directions for games but not for actions.}
     Plots of Fisher discriminant of the highest-scoring
     feature and the mean over the top ten, against game (blue) and action
     (red) labels along the top-$k$ sweep for AdaWorld (left) and Olaf-World (right).
    A high Fisher score indicates that a label is separable across feature coordinates. Game Fisher climbs with $k$ and passes its raw reference (dotted blue lines) on both encoders, showing recovered directions, while action Fisher scores remain near zero at every $k$. Although occasionally exceeding the raw Fisher reference (dotted red/orange lines)---most clearly for Olaf-World---the gains are modest, peaking at 0.071. 
    The VideoFlexTok scores show a similar pattern
    (Appendix~\Cref{tab:sae_corr_fisher}).}
    \label{fig:fisher_lams}
\end{figure}

\textbf{Latents describe the scene, and the action is a small, overlapping
residual on top of it.} Again from \Cref{tab:present}, we see that a handful of directions carry almost all of either LAM's variance on Retro: 4 of 32 dimensions for AdaWorld, 16 of 32 for Olaf-World. This is not just a dimensionality artifact: VideoFlexTok needs four-fifths of its far larger 1,536-d space to reach the same 99\% (Appendix~\ref{app:pca}). Repeating the measurement on null pairs shows why: almost all of that structure remains even with no action taken, and a real transition adds only two or three directions on top. So these are state descriptors with a thin transition-dependent residual, not action codes that merely retain some context.

The four action classes are also not far apart: their centroids sit closer together (0.22--0.42 AdaWorld, 0.25--0.43 Olaf-World; \Cref{tab:present}) than two samples that differ only in the action taken (0.80 and 1.07 respectively; Appendix~\Cref{tab:fisher}). This means the class means differ little compared to the sample-to-sample variation. P2P shows the same pattern.

\textbf{It is difficult to linearly separate actions in latent space.} The
Fisher row of \Cref{tab:present} says that no single coordinate of the raw
latent separates the four action classes, which leaves two readings:
the latent may lack a strong linearly recoverable
action basis, or it may hold that structure in a distributed, potentially superposed form across feature dimensions.
The SAEs tested for the second possibility, but a sparse reparameterization was unable to concentrate action information into a few, individually action-selective features.
Linear action accuracy on the SAE codes (Appendix~\ref{subsec:sae_tables})
stays flat as k increases, never exceeding the raw latent by more than a fraction of a point. At the values of k that preserve reconstruction quality, the linear-to-MLP gap on both LAMs fails to close, and action Fisher does not meaningfully and consistently exceed the raw latent reference.
The game label control confirms the tested SAE configurations work: the linear-to-MLP gap narrows at k=16 and k=32, and game Fisher climbs steeply with k, overtaking its raw-latent reference on both LAMs. This indicates the SAEs isolate game-selective structure when the information is present but merely superposed.
Therefore, the lack of recovery of a comparably
strong, stable, or linearly useful action-selective basis points to the conclusion that there is limited additional recoverable independent action information. This is consistent with action
information with game- and state-dependent visual
variation.
VideoFlexTok shows a similar disparity (Appendix~\Cref{tab:sae_corr_fisher}).

\section{Q2: Is action information decodable into actions inside a known environment?}
\label{subsec:within}

\replaced{\textbf{Nonlinearity and probe depth improve action decoding beyond what feature-axis alignment alone provides.}}{\textbf{Depth, not the coordinate system, is what reads these latents}}
(\Cref{tab:probes}). On P2P
(multi-label, 10 keys) Olaf-World roughly doubles AdaWorld's exact-match accuracy
and leads on every F1 aggregate; on Retro all three encoders clear the
majority-class baseline. Depth improves every one of these numbers, as
\Cref{subsec:present} anticipates: no single axis separates the classes, so a nonlinear boundary can use structure that a linear one cannot. The
answer to Q2 is therefore yes at every depth we measure, but only as decodability inside environments the probe was fitted on. These pooled probes can also use game identity, so this result does not show a mapping from latents to actions that is shared across games (see below and Q3).

\begin{table}[t]
\caption{\textbf{Q2: within-environment probe results.} Deeper probes decode actions well above baseline for every encoder, on both P2P and Retro.
VideoFlexTok consistently achieves higher performance on Retro, although differences in latent dimensionality complicate direct comparison with the latent-action models.
}
\label{tab:probes}
\centering
\small
\begin{tabular}{lccc}
\toprule
& AdaWorld & Olaf-World & VideoFlexTok \\
\midrule
\multicolumn{4}{l}{\textit{P2P --- linear probe}} \\
Exact match acc. & 26.0\% & 43.9\% & --\\
Hamming loss & 0.109 & 0.086 & --\\
Micro F1 & 0.429 & 0.615 & --\\
Macro F1 & 0.226 & 0.434 & --\\
Exact match acc., MLP-2 & 56.8\% & 63.9\% & --\\
\midrule
\multicolumn{4}{l}{\textit{Retro --- action accuracy} (majority 30.6--31.0\%)} \\
Linear & 45.1\% & 48.7\% & 65.6\%\\
MLP-1 & 57.5\% & 64.5\% & 82.1\% \\
MLP-2 & 70.4\% & 73.9\% & \textbf{82.2\%} \\
\midrule
\multicolumn{4}{l}{\textit{Retro --- game accuracy} (193 classes)} \\
Linear & 75.8\% & 83.8\% & 99.2\%\\
MLP-2 & 98.2\% & 98.4\% & 99.2\%\\
\addlinespace[2pt]
Null transition, MLP-2 & 98.7\% & 98.8\% & 99.2\%\\
\bottomrule
\end{tabular}
\end{table}

\textbf{Accuracy varies widely across keys and across games.} Each number in
\Cref{tab:probes} is an average, over the ten keys on P2P and over the 193 games
on Retro, and accuracy is not uniform along either axis. 
\replaced{On P2P, per-key F1 broadly follows label frequency: the rarest keys have near-zero F1 under the linear probes (Appendix~\Cref{tab:perkey}). Deeper probes, however, improve F1 for every key, including most of those that the linear probes fail to decode. Thus, near-zero linear F1 indicates a limitation of the probe, not that the corresponding key is absent from the latent.}{Per-key F1 on P2P follows the label frequencies and the rarest keys sit at or near zero under both linear probes, but depth lifts every key and lifts most those the linear probe fails on (\Cref{tab:perkey}): a near-zero linear F1 is a fact about the probe, not evidence that the key is absent from the latent.}
\deleted{ Across games we measure the
spread with a different protocol: one probe per game, trained and tested only on
that game's samples, for 193 independent fits (Appendix~\ref{app:per-game}).}
\replaced{The same variation appears across Retro games. Probes fitted on a single game cannot use game identity, and still reach mean accuracies of 0.48--0.59 (linear) and 0.70--0.76 (MLP-2) for the two LAMs. Per-game accuracy ranges from the game's majority-class baseline to perfect for every encoder (Appendix~\ref{app:per-game}). For AdaWorld, a sizeable minority of games are at or below their baseline with a linear probe, compared with only one at MLP-2. The average score reported across all games therefore hides substantial differences in how easily actions can be decoded from individual games.}{Per-game accuracy spans almost the whole achievable range for every encoder, from
a game's own majority baseline up to perfect, so a pooled figure summarises a
broad distribution rather than describing a typical game --- and the low end is
again a probe effect, since a sizeable minority of AdaWorld's 193 games fall at
or below their own baseline linearly against one at MLP-2.}

\begin{figure}[t]
    \centering
    \includegraphics[width=0.75\textwidth]{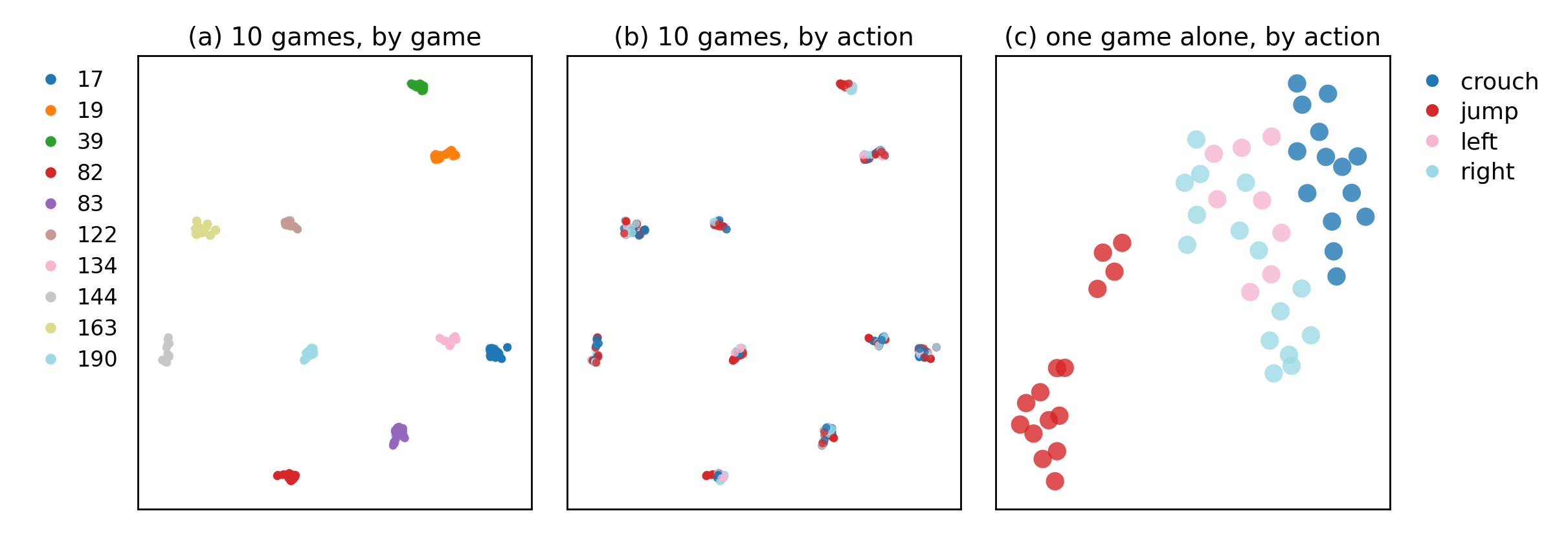}
    \caption{
    \textbf{Actions separate inside a game and not across games.}
    UMAP plots of VideoFlexTok latents on the Retro dataset. (a) and (b)
    are the same embeddings colored twice: the ten islands of (a) are the ten games,
    and in (b) the same islands carry the four action colors, with no color
    holding a region of its own across the plot. (c) fixes one specific game, 
    and actions are easier to separate. This is evidence that latents mostly encode the scene, and that latent action information is only a small, strongly entangled residual. Additional global and per-game latent projections are provided in Appendix~\ref{app:latent_vis}}
    \label{fig:umap_game_action}
\end{figure}

\textbf{\added{Pooled decoding does not imply a shared action representation.}}
\added{The per-game results are consistent with two possibilities: different games may
require different mappings from latent to action, or a shared mapping may simply be
harder to decode in some games. The pooled probe cannot distinguish these explanations
because it is trained on all 193 games, and game identity itself is linearly decodable
(99.2\% for VideoFlexTok and 75.8--83.8\% for the LAMs; 
\Cref{tab:probes}). }
\Cref{fig:umap_game_action}
\added{ shows the same separation geometrically: latents cluster by game, while action
labels do not occupy consistent regions across those clusters. The pooled probe can
therefore exploit game-specific information when predicting actions. We test whether
action decoding generalizes across games in }
\Cref{subsec:cross}\added{.}

\deleted{The measurement cannot
distinguish two explanations of this spread: each game may need a different
mapping from latent to action, or one mapping may serve all games and simply be
harder to apply in some of them. It does fix the condition under which the pooled
numbers were obtained: the pooled probe is trained on data from all 193 games,
and game identity is linearly decodable (99.2\% for VideoFlexTok, 75.8--83.8\%
for the LAMs; \Cref{tab:probes}), so that probe is free to apply a different
decision rule in each game --- and the accuracy it reaches therefore requires interface claim, and it is the level that fails.} \deleted{Table 3 is the performance comparison of one
fitted probe on two test sets. 39 of the 193 Retro games are held out whole (Section A.5); the probe is
fitted on a random 80\% of the labeled datapoints of the other 154. The within column scores that
probe on the 20\% of samples it held back, every one of which comes from a game it was fitted on.
The cross column scores the same probe on every row of the 39 games it has never seen.
labeled actions in every game it is scored on, which is the requirement an
action interface exists to remove. \Cref{fig:umap_game_action} makes the same
point geometrically: the latents cluster by game, no action color holds a region
across those clusters, and the structure visible inside one game is invisible
between them. \textcolor{red}{\Cref{subsec:cross} removes the condition.}}

\section{Q3: Do action predictors trained in known environments transfer to new environments?}
\label{subsec:cross}

\begin{table}[t]
\caption{
\textbf{Within-game accuracy gains do not transfer to games never seen.} One fitted probe per row, scored on two test
sets: \emph{Within}, the 20\% of samples held back from the 154 training games,
and \emph{Cross}, every sample from the 39 games held out entirely. $\Delta$ is
the cost of never having seen the environment. The drop is largest for the MLP-2 probe.}

\label{tab:crossgame}
\centering\small
\begin{tabular}{lccc}
\toprule
& \multicolumn{3}{c}{Action accuracy (\%)} \\
\cmidrule(lr){2-4}
& Within (154 games) & Cross (39 unseen) & $\Delta$ \\
\midrule
\multicolumn{4}{l}{\textit{Linear probe}} \\
AdaWorld            & 45.3 & 42.2 & $-3.0$ \\
Olaf-World          & 49.5 & 45.0 & $-4.5$ \\
VideoFlexTok        & 66.5 & 53.2 & $-13.3$ \\
\midrule
\multicolumn{4}{l}{\textit{MLP-2 probe}} \\
AdaWorld            & 71.1 & 40.8 & $-30.3$ \\
Olaf-World          & 74.5 & 41.3 & $-33.1$ \\
VideoFlexTok        & 82.6 & 50.9 & $-31.7$ \\
\bottomrule
\end{tabular}
\end{table}

\begin{table}[t]
\caption{
\textbf{Cross-environment accuracy is low on most held-out games, with a wide spread.} This is the \emph{same} probe as the MLP-2 cross cell of
\Cref{tab:crossgame}, tested across the 39 held-out games. The per-game means reproduce the pooled cross accuracies
there to within $0.5$ points. \emph{Fraction above baseline} is the share of the
39 games on which the probe beats that game's own majority class.
\emph{Entanglement ratio} is the mean pairwise L2 distance of (same action, different
game) over (different action, same game), measured on the full corpus. A ratio above 1 means changing the game moves the
representation more than changing the action: games determine latents' coordinates more than actions do.}
\label{tab:pergame_cross}
\centering\small
\begin{tabular}{lcccc@{\hskip 1.5em}c}
\toprule
& Mean & Min--Max & Median & Fraction above baseline & Entanglement ratio \\
\midrule
AdaWorld     & 40.8 & 23.4--91.1 & 36.9 & 0.85 & 1.18 \\
Olaf-World   & 41.5 & 23.4--81.1 & 39.3 & 0.85 & 1.34 \\
VideoFlexTok & 51.3 & 28.7--96.4 & 49.6 & 0.95 & 1.38 \\
\bottomrule
\end{tabular}
\end{table}

\textbf{\replaced{Nonlinear probe capacity}{Depth} buys accuracy inside the training environments and costs it
outside them.} Replacing the linear probe with MLP-2 adds tens of points inside the training games, for both LAMs, and subtracts points on the held-out games, for every encoder (\Cref{tab:crossgame}). This sign flip, together with the finding that action information is entangled with game identity (\Cref{tab:probes}), suggests that the MLP is exploiting nonlinear, game-conditioned associations between representation and controller label rather than learning an environment-invariant action rule: such associations help once the probe has already seen the relevant games, but carry over poorly to games it has not. The linear probe scores lower within-environment (\Cref{tab:probes}), but its weaker signal transfers more reliably and stays above chance in unseen environments.

\textbf{The failure is not concentrated in a few held-out games.} \Cref{tab:pergame_cross} breaks the MLP-2 cross cell out by test game: the
median (36.9--49.6\%) lies within 4 points of the mean, although the range is wide. The probe beats the
majority class of 85\% of held-out games for both LAMs and 95\% for VideoFlexTok, so the mapping carries some information; but its accuracy on unseen games stays far below its within-environment accuracy (\Cref{tab:crossgame}).

\textbf{Entanglement points the same way.} Every Retro ratio exceeds 1
(\Cref{tab:pergame_cross}): changing the game moves the representation
substantially more than changing the action, and it does so for the tokenizer as
much as for the two LAMs. On P2P, AdaWorld
sits at parity and Olaf-World marginally below, consistent with the corpus
difference (a P2P action produces broadly the same optical signature in every
game, whereas the Retro controls drive different sprites, physics and
scroll behavior in each of the 193 titles).

\section{Discussion}


\paragraph{Actions are decodable within environments, but the mapping transfers poorly, most for nonlinear probes.} Action labels can be predicted from all three
representations (Q1), and decoded wherever the probe has seen the environment
(Q2), but a single fitted latent-to-action mapping does not carry well to an
environment it was not fitted on (Q3), especially for the nonlinear probe. Decodable action information in these
representations is therefore environment-specific, consistent with the
entanglement evidence.

\paragraph{Probe capacity makes a representation look more transferable than it
is.} Depth \added{and nonlinearity} add tens of points inside the fitted environments and subtract points
outside them (\Cref{tab:crossgame}), so the extra capacity buys game-conditioned
associations rather than an environment-invariant action rule (entanglement ratios and per-game breakdown of \Cref{tab:pergame_cross}
independently support this claim). Two consequences follow. First, evaluation on held-out samples from known environments overstates the
quality of a representation as a transferable action interface. Second,
the linear probe is a more honest estimate of decodability of the latents in a new environment (across all probes): above chance but far below maximum
within-environment numbers. If transferable shared action structure corresponds with linearly decodable action information, the inability of the top-$k$ SAEs studied to recover additional linearized action-related structure could help explain why nonlinear probes do not outperform
linear probes in unseen environments.

\paragraph{The result does not depend on which LAM is stronger.} Olaf-World
outperforms AdaWorld on every probe experiment, yet its entanglement ratio is the higher of the two (game
identity dominates action \emph{more} in its latent by that measure), even as its
accuracy and Fisher separability are both higher. Moreover, Olaf-World's MLP-2 cross-environment drop is the
larger of the two in absolute terms (\Cref{tab:crossgame}), so better within-environment decodability does not guarantee better transfer.

\paragraph{The best within-environment encoder is not a LAM.} \label{lim-future-conc} VideoFlexTok has no
inverse-dynamics objective and no action supervision of any kind, yet reads Retro
actions better than either LAM at every probe depth (\Cref{tab:probes}). The
comparison confounds four factors at once (training objective, latent width, input window, and training corpus) and a width-only control that truncates the latent along the token axis
(Appendix~\ref{subsec:vft_sweep}) narrows the gap, so we report the advantage as an observation rather than an architectural result. A natural next step is to train a LAM with VideoFlexTok's latents as
alignment target, in place of Olaf-World's V-JEPA~2 teacher.

\paragraph{Limitations.} We study two closely related LAMs, AdaWorld and Olaf-World, so our conclusions are specific to these models and their learned representations. We deliberately evaluate across video games to test whether latent action representations transfer across games; whether the same findings hold in other action domains, such as robotics, remains to be tested. In Retro, action labels need not correspond to the same in-game behavior across games or within-game states. For example, a label such as \texttt{jump} does not necessarily produce the same visual transition in every example. Consequently, each action class can contain heterogeneous visual effects, adding variability within the class. Moreover, our Retro controller holds one action for 4 frames after 16 idle frames, which makes the action and its visual effect strongly correlated by design. Our controls remove the transition (null pairs) but do not separate the action from its visual consequence: a probe may read the visual change rather than an action code. Controls that mask or perturb action-correlated visual cues are left to future work. A separate limitation is that our default frame-pair construction uses class-dependent spacing, which can provide an additional cue to the probes. The cross-game drop persists under a fixed-spacing control for both LAMs (Appendix~\Cref{tab:pairrule}), suggesting that this cue does not account for the transfer gap. Because the fixed-spacing control changes the evaluated frame pairs, it does not isolate frame spacing from differences in visual content.

\section{Related Work}
\label{sec:related_work}

\noindent\textbf{World Models and Latent Actions.}
World models learn predictive representations of environment dynamics. Early world models combined compact visual representations with action-conditioned latent dynamics from interaction trajectories~\citep{worldmodels}. Latent-action methods relax the need for recorded actions by inferring latent control variables directly from visual transitions. LAPO~\citep{schmidt2024learning} infers latent actions and learns predictive dynamics from trajectories without action labels, and uses the learned representations for policy pretraining. Genie~\citep{genie} learns discrete latent actions from video to condition an interactive generative world model. AdaWorld~\citep{adaworld} uses continuous latent actions to condition a pretrained world model. Olaf-World~\citep{olaf} focuses on aligning continuous latent actions across visual contexts. More recent work explores joint latent-action and world-model training in CoLA-World~\citep{wang2025co} and factorized latent actions for multi-entity dynamics in FLAM~\citep{wang2026factored}.

\noindent\textbf{Understanding Latent Action Spaces.} Recent work examines whether latent actions encode controllable actions or more general sources of visual change.  \citet{learn} show that, under a linear model, latent-action learning can recover principal directions from a mixture of controllable state changes and exogenous variation, so the learned representation need not correspond to action alone.  Empirically, \citet{wild} find that latent actions learned from in-the-wild video can capture spatially localized, camera-relative transformations in the absence of a shared embodiment.  Olaf-World~\citep{olaf} also evaluates cross-context alignment of latent actions through linear probing.

\noindent\textbf{Video Tokenizers.}
Video tokenizers compress videos into representations suitable for downstream generative modeling. Many approaches encode videos into fixed spatiotemporal grids of tokens using VAE- or VQ-VAE-based architectures~\citep{vqvae}. VideoFlexTok~\citep{videoflextok} uses video VAE latents and resamples them into a variable-length, coarse-to-fine token sequence, with earlier tokens capturing higher-level semantic information and later tokens progressively adding visual detail. Unlike the latent-action models studied above, VideoFlexTok is trained to represent visual content rather than to infer latent actions. We include it as a visual-representation baseline to test whether action information observed in LAM latents is specific to latent-action learning or can also emerge in a general-purpose video representation learned without an action-related objective.


\section{Conclusion}
\label{sec:conclusions}

We investigated whether pretrained latent action models learn action representations that remain consistent across environments. Action labels are clearly decodable within environments seen during fitting, but the same latent-to-action mapping generalizes poorly to unseen ones, mostly for nonlinear probes. Increasing probe capacity improves within-environment decoding far more than cross-environment transfer. Thus, the limitation is not that actions cannot be decoded, but the lack of a stable, environment-independent mapping between latent representations and actions. A general-purpose video tokenizer shows the same pattern while providing the strongest within-environment action signal of any representation we evaluate. 
Together, these results show that strong action decodability does not by itself imply a transferable action representation. Understanding which learning objectives and architectural choices promote this consistency remains an important open question.

\begin{ack}
Cees G. M. Snoek is (partially) funded by the Horizon Europe project ELLIOT (GA No. 101214398). We thank SURF for providing access to the Dutch national supercomputer Snellius, which was used to conduct the experiments presented in this paper.
\end{ack}


\bibliographystyle{plainnat}
\bibliography{references}





\newpage
 
\appendix
\section*{Appendix}
\Cref{app:protocol} describes the encoders, the two corpora, the frame spacing, the P2P subset,
and the held-out-game split of \Cref{subsec:cross}; \Cref{app:gamelist} names all 193 Retro games.
\Cref{app:sae_disentanglement} is the sparse-basis control of Q1.
\Cref{app:decodability} gives the per-game, per-key and per-width detail of
Q2. \Cref{app:geometry} collects the geometry, projection and visual-content
analyses, which characterize the latent spaces but do not directly answer any level of
Q1--Q3.

\section{Corpora, encoders, and protocol}
\label{app:protocol}

\subsection{Implementation details}
\label{app:configs}


\Cref{tab:runconfig} collects the configurations used in our experiments. These details are provided for reproducibility.

\begin{table}[h]
\caption{\textbf{Model and extraction configurations.} Widths are the latent representations used by the probes: 32 for AdaWorld and Olaf-World, and either the $32\times6$ token prefix or the full $256\times6$ sequence for VideoFlexTok. The evaluated AdaWorld and Olaf-World checkpoints use the same encoder/decoder depths, channel width, and number of attention heads; Olaf-World uses causal temporal attention in its encoder. Its Retro inputs are evaluated at $256\times256$, below the checkpoint's training resolution of $272\times480$.}
\label{tab:runconfig}
\centering\small
\begin{tabular}{llll}
\toprule
& AdaWorld & Olaf-World & VideoFlexTok \\
\midrule
Checkpoint      & \texttt{Little-Podi/} & \texttt{YuxinJ/} & \texttt{EPFL-VILAB/} \\
                & \texttt{AdaWorld}     & \texttt{Olaf-World} & \texttt{videoflextok\_d18\_d28} \\
Parameters      & ${\sim}500$M & ${\sim}500$M & 286.7M \\
Blocks          & 16 enc.\ $+$ 16 dec. & 16 enc.\ $+$ 16 dec. & 18 \\
Channels        & 1024 & 1024 & --- \\
Attention heads & 16 & 16 & --- \\
Bottleneck      & VAE & VAE & FSQ, 6-d code, 64{,}000 entries \\
Latent width    & 32 & 32 & 192 ($32\times6$) or 1536 ($256\times6$) \\
Input frames    & 2 & 2 & 17 \\
Retro input res.& $256\times256$ & $256\times256$ & $256\times256$ \\
P2P input res.  & $640\times480$\,$\rightarrow$\,$256\times256$ & $272\times480$ & --- \\
\bottomrule
\end{tabular}
\end{table}

\noindent Checkpoints:
\href{https://huggingface.co/Little-Podi/AdaWorld}{huggingface.co/Little-Podi/AdaWorld},
\href{https://huggingface.co/YuxinJ/Olaf-World}{huggingface.co/YuxinJ/Olaf-World},
\href{https://huggingface.co/EPFL-VILAB/videoflextok_d18_d28}{huggingface.co/EPFL-VILAB/videoflextok\_d18\_d28}.
For VideoFlexTok we read the continuous pre-quantization FSQ vectors, so the
codebook size affects the encoder's training but not the vectors we probe.

\subsection{Retro corpus construction}
\label{app:retro_corpus}

\begin{figure}[h]
    \centering
    \includegraphics[width=0.6\linewidth]{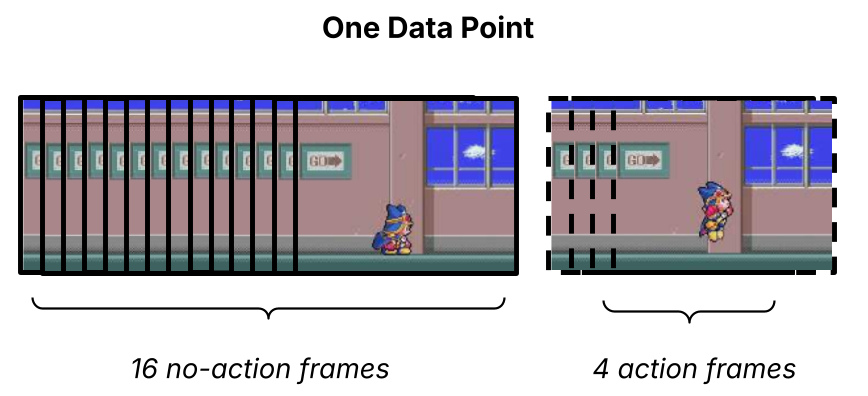}
    \caption{Custom sampling mechanism for the Retro dataset.}
    \label{fig:retro_data}
\end{figure}

Frames are collected with the \texttt{random\_action\_agent} of
GenieRedux~\citep{Savov_2025_CVPR}, sampling the 20-frame cycle of
\Cref{fig:retro_data}: the agent idles for 16 frames and then holds one randomly
chosen action for the final 4, so that a single action's visible effect is
isolated per cycle and the encoders are given a clean signal to encode. The 193 game ids span 98 NES, 63 SNES, 24 Master System,
7 Game Boy and 1 Atari 2600 title. The corpus was hand-curated: the collection
script skips a ROM only when \emph{none} of the four action buttons maps to
anything in that game's action space, so it does not by itself guarantee that all
four are present, and the 193 titles were selected by hand from what it produced.
Cycles whose sampled button has no mapping in a given game are emitted without an
action label and are excluded from every probe. What this rule does \emph{not}
guarantee is that a mapped button has the visual effect its name implies, and we
do not measure that agreement.

\subsection{How far apart the two frames are}
\label{app:pairrule}

The pair handed to AdaWorld and Olaf-World \emph{brackets} the action's visible
consequence rather than straddling a single step, so the intermediate trajectory
is never shown. VideoFlexTok needs 17 frames to match its 4$\times$ temporal
compression, so its window extends into the genuine frames preceding and
following the action window, and it is \emph{not}
positioned identically for every class: \texttt{jump} windows are advanced by
$10$ frames so they contain the jump's visible consequence, while the other three
are contiguous.

How long a press takes to show on screen differs by action, so the two frames
are spaced accordingly: 11 frames apart for \texttt{jump}, which has to leave the
ground and land again, 7 for \texttt{right} and \texttt{left}, and 4 for
\texttt{crouch}. Every Retro number in the main text uses this
per-action spacing. Spacing that depends on the label is a cue in its
own right, and changing it changes \emph{which} pairs exist, not merely how
they are labeled. The worry is therefore that the paper's central claim, that a
decoder which works within an environment does not transfer to a new one, is an
artifact of the spacing we happened to run. We re-ran both LAMs, on
both splits and at all three depths, with a fixed 4-frame spacing for
every action; \Cref{tab:pairrule} compares the two.

\begin{table}[h]
\caption{Change in action accuracy on the held-out games of Q3 (percentage
points) under each frame spacing. All changes are negative for both encoders, so the failure to transfer does not depend on the
spacing. The within/cross fitting here precedes the row-matching correction applied in \Cref{tab:crossgame}; the per-action rows differ from the corresponding $\Delta$ values of \Cref{tab:crossgame} by at most 1.1 points.}
\label{tab:pairrule}
\centering\small
\begin{tabular}{llccc}
\toprule
& spacing & linear & MLP-1 & MLP-2 \\
\midrule
AdaWorld   & fixed      & $-2.03$ & $-11.90$ & $-23.90$ \\
           & per-action & $-2.81$ & $-13.31$ & $-29.81$ \\
\midrule
Olaf-World & fixed      & $-1.68$ & $-13.70$ & $-25.12$ \\
           & per-action & $-3.71$ & $-17.23$ & $-32.05$ \\
\bottomrule
\end{tabular}
\end{table}

\subsection{P2P corpus composition}
\label{app:p2p_corpus}

\Cref{tab:p2p_keys} gives the label and game distribution of the P2P subset
described in \Cref{subsec:datasets}, against which the per-key F1 columns of
\Cref{tab:perkey} are read. The ten keys are \texttt{w}, \texttt{a}, \texttt{s},
\texttt{d}, the four arrow keys, \texttt{LeftShift}, \texttt{f} and
\texttt{none}, and a frame pair may carry any subset of them.

In this dataset, a resolution filter corresponds to a game filter. That is why the composition is reported at all:
this subset is not interchangeable with a differently filtered one drawn from the
same release.

\begin{table}[H]
\caption{P2P corpus composition, full subset B (999{,}720 samples over 291 sessions
and 15 games, mean 1.31 keys held per sample). \texttt{w} dominates at 42.8\%, and
the game distribution is highly concentrated: the top three games account for
68\% of samples. This skew is why the per-key results of \Cref{tab:perkey}
describe this particular subset rather than P2P as a whole.}
\label{tab:p2p_keys}
\centering
\small
\begin{tabular}{lr@{\hspace{3em}}lrr}
\toprule
Key & share of samples & Game & samples & share \\
\midrule
\texttt{w}          & 42.76\% & be-a-snake               & 264{,}206 & 26.43\% \\
\texttt{none}       & 22.54\% & blade-ball               & 264{,}036 & 26.41\% \\
\texttt{d}          & 16.22\% & death-ball               & 155{,}358 & 15.54\% \\
\texttt{a}          & 13.89\% & blade-ball-elemental     & 68{,}409  & 6.84\% \\
\texttt{UpArrow}    & 10.54\% & be-a-dragon              & 53{,}697  & 5.37\% \\
\texttt{s}          & 7.56\%  & be-a-shark               & 53{,}265  & 5.33\% \\
\texttt{LeftArrow}  & 7.20\%  & be-a-tornado             & 43{,}766  & 4.38\% \\
\texttt{RightArrow} & 7.01\%  & unknown                  & 23{,}541  & 2.35\% \\
\texttt{LeftShift}  & 2.57\%  & be-a-alligator           & 18{,}295  & 1.83\% \\
\texttt{f}          & 0.88\%  & be-a-trex                & 15{,}863  & 1.59\% \\
                    &         & nature-disaster-survival & 14{,}800  & 1.48\% \\
                    &         & bear-simulator           & 10{,}858  & 1.09\% \\
                    &         & roblox-rally-racing      & 7{,}737   & 0.77\% \\
                    &         & snake-simulator          & 5{,}448   & 0.54\% \\
                    &         & jujutsu-shenanigans      & 441       & 0.04\% \\
\bottomrule
\end{tabular}
\end{table}

\subsection{The held-out-game split}
\label{app:split}

The cross-environment split of \Cref{subsec:cross} partitions the 193 Retro
games, not the samples. 39 games are drawn once from the game list and contribute \emph{no} training samples to any
probe. The probe of \Cref{tab:crossgame} is fitted
once, on a random 80\% of the labeled samples of the 154 training games, and then
scored twice: on the 20\% of those samples it held back (\emph{within}) and on
every labeled sample of the 39 held-out games (\emph{cross}). The two columns
share one set of weights, so there is no difference in training corpus, training-set
size, sample order, or initialization.

\begin{table}[h]
\caption{Sample counts and majority baselines for both test sets. The two LAMs share a
sample set; VideoFlexTok's is smaller because its 17-frame input window yields
fewer windows per clip. Class frequencies are of the test set named in the row.}
\label{tab:splitrows}
\centering\small
\begin{tabular}{llcccccc}
\toprule
& & train & test & right & left & crouch & jump \\
\midrule
\multicolumn{8}{l}{\textit{AdaWorld and Olaf-World}} \\
& within & 302{,}677 & 75{,}669  & 31.1 & 15.2 & 23.0 & 30.8 \\
& cross  & 302{,}677 & 101{,}942 & 29.5 & 14.8 & 26.2 & 29.5 \\
\midrule
\multicolumn{8}{l}{\textit{VideoFlexTok}} \\
& within & 281{,}858 & 70{,}465  & 30.8 & 15.4 & 23.0 & 30.8 \\
& cross  & 281{,}858 & 95{,}264  & 29.4 & 14.9 & 26.3 & 29.5 \\
\bottomrule
\end{tabular}
\end{table}

\Cref{tab:splitrows} gives the sample counts and class frequencies of both test
sets. The two differ by at most 1.6 points of majority baseline, so $\Delta$ in
\Cref{tab:crossgame} is not a change in how hard the 4-way problem is:
\texttt{crouch} is 3 points commoner in the held-out games and \texttt{right} 1.6
points rarer, which moves the majority class but not the difficulty.

\subsection{The 193 Retro games}
\label{app:gamelist}

\Cref{tab:gamelist} names every game in the Retro corpus. 

\begingroup
\tiny
\setlength{\LTcapwidth}{\textwidth}
\setlength{\LTpre}{8pt}\setlength{\LTpost}{2pt}\renewcommand{\arraystretch}{0.75}
\newcommand{\gbrk}{\hspace{0pt}}
\newcolumntype{G}{>{\raggedright\arraybackslash}p{0.265\textwidth}}
\begin{longtable}{@{}r@{\hspace{0.4em}}G@{\hspace{0.6em}}r@{\hspace{0.4em}}G@{\hspace{0.6em}}r@{\hspace{0.4em}}G@{}}
\caption{\normalsize The 193 stable-retro games of the Retro corpus: 98 NES, 63
SNES, 24 Master System, 7 Game Boy and 1 Atari 2600 title. The 39 marked $\dagger$ are the
held-out games of \Cref{app:split}, which contribute no training sample to any
probe; the other 154 are the training games. All 193 contribute to the pooled
analyses of \Cref{subsec:present} -- \Cref{subsec:within}.}

\label{tab:gamelist} \\
\toprule
\endfirsthead
\multicolumn{6}{@{}l}{\itshape \Cref{tab:gamelist}, continued from the previous page.} \\
\toprule
\endhead
\endfoot
\bottomrule
\endlastfoot
1 & 8Eyes-Nes & 2 & ActionPachio-Snes & 3 & AddamsFamily-Nes \\
4 & AdventureIsland-GameBoy & 5 & AdventureIsland3-Nes & 6 & AdventureIslandII-Nes \\
7 & AdventuresOfDrFranken-Snes & 8 & AdventuresOfKidKleets-Snes & 9 & AdventuresOfMightyMax-Snes \\
10 & Adventures\gbrk Of\gbrk Rocky\gbrk And\gbrk Bullwinkle\gbrk And\gbrk Friends-\gbrk Nes & 11 & Adventures\gbrk Of\gbrk Rocky\gbrk And\gbrk Bullwinkle\gbrk And\gbrk Friends-\gbrk Snes & 12 & AdventuresOfStarSaver-GameBoy \\
13 & AdventuresOfYogiBear-Snes$^{\dagger}$ & 14 & AeroTheAcroBat-Snes$^{\dagger}$ & 15 & AeroTheAcroBat2-Snes \\
16 & AlfredChicken-GameBoy$^{\dagger}$ & 17 & AlfredChicken-Nes & 18 & Alien3-Sms$^{\dagger}$ \\
19 & Amagon-Nes & 20 & Asterix-Sms & 21 & Asterix-Snes \\
22 & AsterixAndObelix-GameBoy & 23 & AsterixAndTheSecretMission-Sms$^{\dagger}$ & 24 & Astyanax-Nes \\
25 & Athena-Nes & 26 & AtlantisNoNazo-Nes & 27 & AttackOfTheKillerTomatoes-Nes \\
28 & BanishingRacer-GameBoy & 29 & Barbie-Nes & 30 & BartSimpsonsEscapeFromCampDeadly-GameBoy \\
31 & BioMiracleBokutteUpa-Nes & 32 & BombJack-GameBoy & 33 & BoogermanAPickAndFlickAdventure-Snes$^{\dagger}$ \\
34 & BramStokersDracula-Snes & 35 & BronkieTheBronchiasaurus-Snes & 36 & BubbleBobble-Nes \\
37 & BubbleBobble-Sms & 38 & BubsyII-Snes & 39 & BugsBunnyBirthdayBlowout-Nes \\
40 & Castlevania-Nes & 41 & CastlevaniaIIIDraculasCurse-Nes & 42 & CatNindenTeyandee-Nes \\
43 & ChesterCheetahTooCoolToFool-Snes$^{\dagger}$ & 44 & ChuckRock-Sms & 45 & ChuckRock-Snes \\
46 & CircusCharlie-Nes & 47 & Cliffhanger-Nes & 48 & ConquestOfTheCrystalPalace-Nes \\
49 & CyberShinobi-Sms & 50 & DananTheJungleFighter-Sms & 51 & Darkman-Nes \\
52 & DeepDuckTroubleStarringDonaldDuck-Sms & 53 & DennisTheMenace-Snes & 54 & DiggerTheLegendOfTheLostCity-Nes$^{\dagger}$ \\
55 & DinoCity-Snes & 56 & DonDokoDon-Nes & 57 & DonkeyKongCountry2-Snes \\
58 & Donkey\gbrk Kong\gbrk Country3\gbrk Dixie\gbrk Kongs\gbrk Double\gbrk Trouble-\gbrk Snes & 59 & DonkeyKongJr-Nes & 60 & DragonsLair-Snes \\
61 & FamilyDog-Snes & 62 & FelixTheCat-Nes & 63 & FinalBubbleBobble-Sms \\
64 & FirstSamurai-Snes & 65 & FormationZ-Nes & 66 & Foxs\gbrk Peter\gbrk Pan\gbrk And\gbrk The\gbrk Pirates\gbrk The\gbrk Revenge\gbrk Of\gbrk Captain\gbrk Hook-\gbrk Nes$^{\dagger}$ \\
67 & GhostsnGoblins-Nes$^{\dagger}$ & 68 & GhoulSchool-Nes$^{\dagger}$ & 69 & GIJoeARealAmericanHero-Nes \\
70 & GIJoeTheAtlantisFactor-Nes & 71 & Gimmick-Nes & 72 & Great\gbrk Circus\gbrk Mystery\gbrk Starring\gbrk Mickey\gbrk And\gbrk Minnie-\gbrk Snes \\
73 & HarleysHumongousAdventure-Snes$^{\dagger}$ & 74 & Hook-Snes & 75 & IceClimber-Nes \\
76 & IncredibleHulk-Sms & 77 & InspectorGadget-Snes & 78 & IronSwordWizardsAndWarriorsII-Nes \\
79 & JackieChansActionKungFu-Nes$^{\dagger}$ & 80 & JajamaruNoDaibouken-Nes & 81 & JetsonsCogswellsCaper-Nes \\
82 & JetsonsInvasionOfThePlanetPirates-Snes$^{\dagger}$ & 83 & JoeAndMac-Nes & 84 & JoeAndMac-Snes$^{\dagger}$ \\
85 & JourneyToSilius-Nes & 86 & JungleBook-Nes & 87 & KabukiQuantumFighter-Nes$^{\dagger}$ \\
88 & KaiketsuYanchaMaru2KarakuriLand-Nes$^{\dagger}$ & 89 & KaiketsuYanchaMaru3TaiketsuZouringen-Nes & 90 & KamenNoNinjaAkakage-Nes \\
91 & KidKlownInNightMayorWorld-Nes & 92 & KidNikiRadicalNinja-Nes & 93 & LandOfIllusionStarringMickeyMouse-Sms \\
94 & LastActionHero-Snes & 95 & LowGManTheLowGravityMan-Nes & 96 & LuckyDimeCaperStarringDonaldDuck-Sms \\
97 & MagicalQuestStarringMickeyMouse-Snes$^{\dagger}$ & 98 & MagicBoy-Snes & 99 & MagicSword-Snes \\
100 & MarioBros-Nes & 101 & Mask-Snes & 102 & MasterOfDarkness-Sms$^{\dagger}$ \\
103 & MCKids-Nes & 104 & MegaMan-Nes & 105 & MegaMan2-Nes$^{\dagger}$ \\
106 & MetalStorm-Nes & 107 & MickeyMousecapade-Nes & 108 & MightyBombJack-Nes \\
109 & MitsumeGaTooru-Nes & 110 & MonsterInMyPocket-Nes & 111 & MontezumaRevenge-Atari2600 \\
112 & NewZealandStory-Sms & 113 & NinjaCrusaders-Nes$^{\dagger}$ & 114 & NinjaGaiden-Nes \\
115 & NinjaGaiden-Sms & 116 & NinjaGaidenIIITheAncientShipOfDoom-Nes$^{\dagger}$ & 117 & NinjaGaidenIITheDarkSwordOfChaos-Nes \\
118 & NinjaKid-Nes & 119 & OutToLunch-Snes & 120 & PacInTime-Snes \\
121 & PanicRestaurant-Nes$^{\dagger}$ & 122 & PitfallTheMayanAdventure-Snes$^{\dagger}$ & 123 & PizzaPop-Nes$^{\dagger}$ \\
124 & Plok-Snes & 125 & PorkyPigsHauntedHoliday-Snes & 126 & PowerPiggsOfTheDarkAge-Snes \\
127 & PsychicWorld-Sms & 128 & PuttySquad-Snes$^{\dagger}$ & 129 & RadicalRex-Snes \\
130 & RainbowIslands-Nes & 131 & RainbowIslandsStoryOfTheBubbleBobble2-Sms & 132 & Realm-Snes \\
133 & RenAndStimpyShowVeediots-Snes & 134 & RoadRunnersDeathValleyRally-Snes$^{\dagger}$ & 135 & RoboccoWars-Nes \\
136 & RoboCop2-Nes & 137 & RoboCop3-Nes & 138 & RoboCop3-Sms \\
139 & RoboCopVersusTheTerminator-Sms$^{\dagger}$ & 140 & RunningBattle-Sms & 141 & RunSaber-Snes$^{\dagger}$ \\
142 & SDHeroSoukessenTaoseAkuNoGundan-Nes & 143 & SeikimaIIAkumaNoGyakushuu-Nes & 144 & Shatterhand-Nes \\
145 & SimpsonsBartVsTheSpaceMutants-Nes & 146 & SimpsonsBartVsTheWorld-Nes$^{\dagger}$ & 147 & SkuljaggerRevoltOfTheWesticans-Snes \\
148 & Smurfs-Nes & 149 & Smurfs-Snes & 150 & SnowBrothers-Nes$^{\dagger}$ \\
151 & SpankysQuest-Snes & 152 & StarWars-Nes & 153 & SuperAdventureIsland-Snes \\
154 & SuperBCKid-Snes & 155 & SuperCastlevaniaIV-Snes & 156 & SuperGhoulsnGhosts-Snes \\
157 & SuperJamesPond-Snes & 158 & SuperMarioBros-Nes & 159 & SuperMarioBros3-Nes$^{\dagger}$ \\
160 & SuperPitfall-Nes & 161 & SuperStarWars-Snes$^{\dagger}$ & 162 & SuperStarWarsTheEmpireStrikesBack-Snes$^{\dagger}$ \\
163 & SuperTurrican-Snes & 164 & SuperTurrican2-Snes$^{\dagger}$ & 165 & SuperWidget-Snes$^{\dagger}$ \\
166 & SuperWonderBoy-Sms & 167 & SwampThing-Nes & 168 & TazMania-Sms$^{\dagger}$ \\
169 & TeenageMutantNinjaTurtles-Nes & 170 & Terminator2JudgmentDay-Nes & 171 & TetsuwanAtom-Nes \\
172 & TimeZone-Nes & 173 & TinyToonAdventures-Nes & 174 & TinyToonAdventuresBusterBustsLoose-Snes \\
175 & Toki-Nes$^{\dagger}$ & 176 & TomAndJerry-Snes & 177 & TotallyRad-Nes \\
178 & TotalRecall-Nes$^{\dagger}$ & 179 & TreasureMaster-Nes & 180 & TrollsInCrazyland-Nes \\
181 & UruseiYatsuraLumNoWeddingBell-Nes & 182 & WaynesWorld-Nes & 183 & WereBackADinosaursStory-Snes \\
184 & Widget-Nes & 185 & WizardsAndWarriors-Nes & 186 & Wolfchild-Snes \\
187 & WonderBoyInMonsterWorld-Sms & 188 & WrathOfTheBlackManta-Nes & 189 & XMenMojoWorld-Sms \\
190 & YoukaiClub-Nes & 191 & YoukaiDouchuuki-Nes & 192 & YoungIndianaJonesChronicles-Nes \\
193 & ZeroTheKamikazeSquirrel-Snes & & & & \\
\end{longtable}
\endgroup

\section{Q1: Sparse autoencoders}
\label{app:sae_disentanglement}

This section describes the sparse-basis control of
\Cref{subsec:present}: implementation, training, and detailed results.

\subsection{Implementation}
\label{app:sae_implementation}

We implement SAEs with a single hidden layer encoder and a linear decoder. The encoder applies a linear transformation followed by a ReLU non-linearity to map the original latents into a higher-dimensional feature space, and the decoder is a linear layer that reconstructs the original latents from these sparse activations. During training, we apply a top-$k$ mask to the encoder activations (keeping only the $k$ largest values per example) and train the decoder to reconstruct the original latents from these masked activations using mean squared error. The input mean is subtracted before encoding and added back after decoding. This matters most at $k=1$, where disabling it drops reconstruction explained variance from 0.542 to 0.184 and $k=1$ game accuracy from 94.3\% to 26.8\% on VideoFlexTok.
Additionally, decoder columns are unit-normalized at initialization.

SAEs were trained with $k=1,2,4,8,16,32,64$. Feature dimensionality was set to $F=256$ for AdaWorld and Olaf-World (32-dimensional latents) and
$F=512$ for VideoFlexTok (192-dimensional latents) to allow an over-complete sparse basis in each case. 
We also ran a VideoFlexTok sweep at $F=12{,}288$ over the full 1536-dimensional latent; see the note under \Cref{tab:sae_sweep}.


\subsection{Detailed SAE results}
\label{sec:sae_entanglement}


\textbf{SAEs make game identity coordinate-aligned but do not recover a comparably sparse action basis.}

\begin{figure}[H]
    \centering
    \begin{minipage}[b]{0.48\textwidth}
        \centering
        \includegraphics[width=\textwidth]{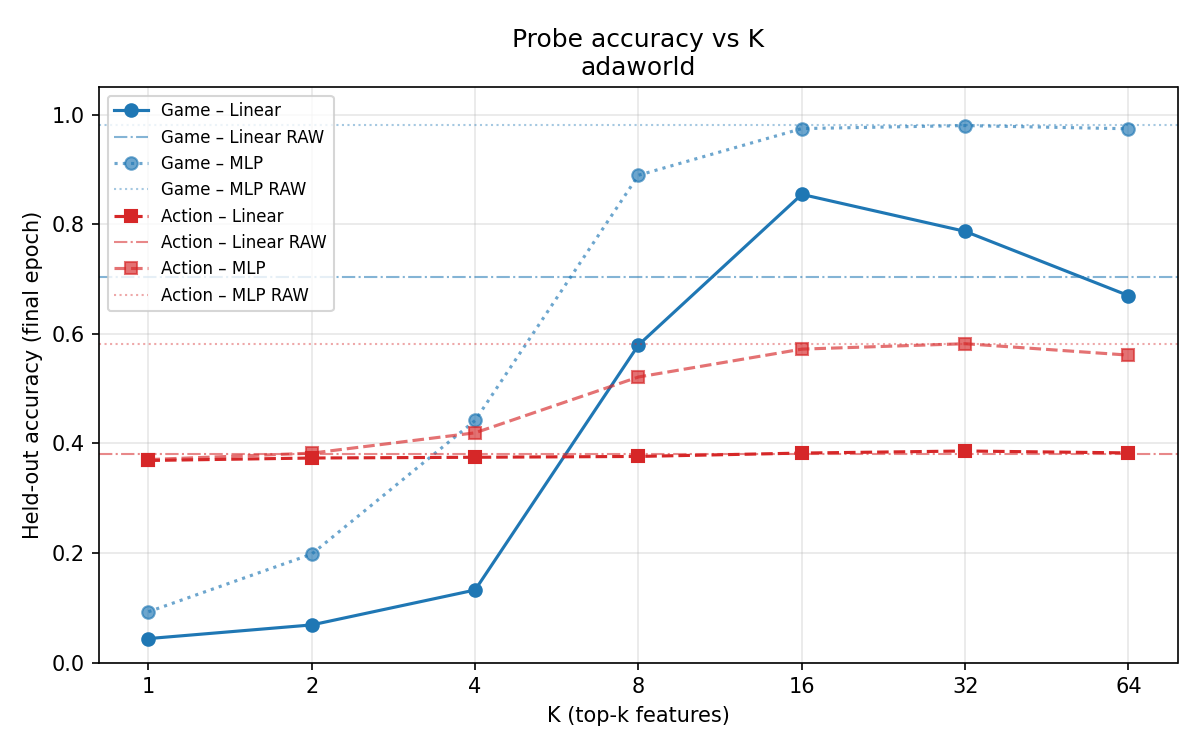}
        \caption{AdaWorld SAE probe accuracy per top-$k$ ($F=256$ over 32-d). The action linear/MLP gap \emph{widens} with $k$ towards the gap the raw latent already has.}
        \label{fig:adaworld_accuracy}
    \end{minipage}
    \hfill
    \begin{minipage}[b]{0.48\textwidth}
        \centering
        \includegraphics[width=\textwidth]{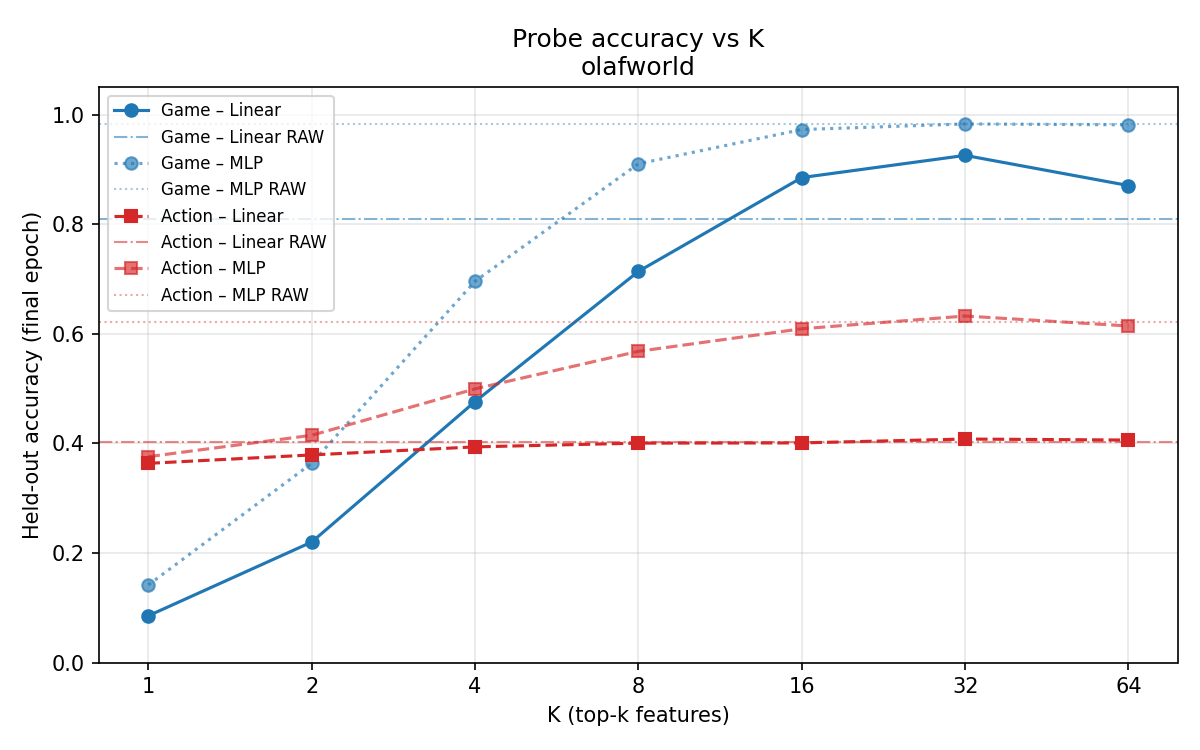}
        \caption{Olaf-World SAE probe accuracy per top-$k$ ($F=256$ over the 32-d latent); horizontal lines are the raw-latent references. Game accuracy climbs from 8.5\% at $k=1$ to 92.6\% at $k=32$, crossing its raw reference; action accuracy is flat on top of its own.}
        \label{fig:olafworld_accuracy}
    \end{minipage}
\end{figure}

\begin{figure}[htbp]
    \centering
    \includegraphics[width=0.48\textwidth]{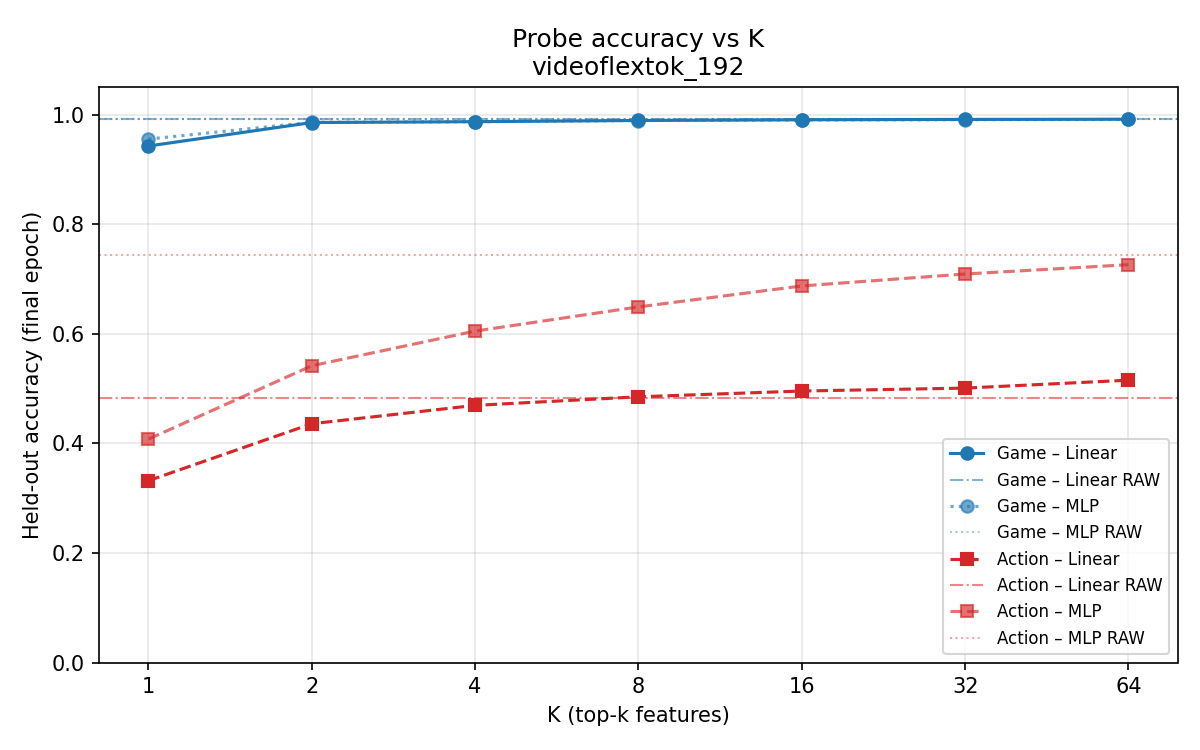}
    \caption{VideoFlexTok SAE probe accuracy per top-$k$ at the configuration of \Cref{app:sae_implementation} ($F=512$ over 192-d). Action accuracy meets and then exceeds its 192-d raw reference from $k=8$, so the sparse code costs no action signal at this width. Unlike the two LAMs it shows no game climb, because it starts saturated at 94.3\% with a single feature.}
    \label{fig:videoflextok_accuracy}
\end{figure}

On the two LAMs, game accuracy is poor when only one feature may fire and
climbs steeply with $k$, overtaking the raw-latent reference in both cases
(\Cref{fig:olafworld_accuracy}, \Cref{fig:adaworld_accuracy}). Useful game information
therefore comes from a \emph{combination} of units rather than a single ``game
neuron''. VideoFlexTok 
is already at 94.3\% with
one feature and saturates by $k=16$, so there is no climb left to observe
(\Cref{fig:videoflextok_accuracy}). The two per-feature statistics agree. Game
correlations rise above their raw references on all three encoders, and game
Fisher scores meet or exceed raw at three or four of seven $k$ on the LAMs
(\Cref{fig:fisher_lams}) and exceed it by a factor of 351 on VideoFlexTok
(\Cref{tab:sae_corr_fisher}).

Action Fisher stays near zero throughout on
Retro (peaking at 0.132 across encoders, against game scores three to four orders
of magnitude larger). This indicates action classes overlap along every single SAE
dimension. The one statistic that moves is correlation: nothing exceeds 0.34, but
the top-10 mean roughly triples on both LAMs and finishes above raw, so sparsity
does redistribute what little action correlation exists. The effect is magnified for VideoFlexTok: correlation is ${\sim}1$ everywhere for games, and Fisher scores increase by orders of magnitude, while action correlation and Fisher scores do not reach raw scores.

\textbf{SAEs recover linear separability in games but not actions.}
 
  For game identity probing, SAEs at top-$k$ 16 and 32 close the gap between linear and MLP-2 accuracy for AdaWorld and Olaf-World, with linear probing on the sparse code rising above the raw-latent accuracy score. This supports the finding from \Cref{tab:sae_corr_fisher} that game identity can be reparameterized into explicit directions in the sparse space.
 Given the
 null-transition control of \Cref{subsec:present}, in which game
 identity decodes at 98--99\% on this corpus from every representation we hold
 (including the null-transition latents, \Cref{subsec:within}), game identity information is already non-linearly separable from action information in the encodings. The effect of the SAE is therefore to linearize game identity information.
  


For actions, by contrast, SAE encodings change little. Accuracy is flat in $k$ on all three encoders and never more than a fraction of a point above the raw latent
(\Cref{tab:sae_sweep}). On the LAMs the linear--MLP gap
does \emph{not} narrow for $k>8$ (AdaWorld) and $k>16$ (Olaf-World), even though explained variance approaches 1 and fewer features are dead. This indicates that the SAE is not linearizing an action signal.


\textbf{P2P results.} These findings do not extend to the P2P dataset. Running the
same sweep on P2P, we find that action decoding, correlation and Fisher all rise above raw
together and the action Fisher exceeds the game Fisher, reversing the Retro
ordering. That reversal is not safe to lean on: \texttt{none} is one of the P2P
action classes, so a single ``no key held'' feature can lift all three statistics
at once. No conclusive claim about P2P can therefore be drawn from the sparse-basis results.

\textbf{Summary.} Part of the apparent game entanglement is an artifact of the
coordinate system: a sparse reparameterization recovers game information the raw
basis hides, for both LAMs on Retro and again on P2P
(\Cref{tab:sae_sweep}). 
In the same
enlarged basis, linear action decoding and action Fisher scores on Retro are largely unchanged. 
For
AdaWorld and Olaf-World, a possible reading is that the raw representations do not
contain a linearly recoverable action structure to disentangle. 
In the case of VideoFlexTok, SAEs similarly do not discover additional structure, but the raw baseline has higher linear decodability and coordinate-aligned action structure.


\subsection{The sweeps in numbers}
\label{subsec:sae_tables}
This section includes additional plots and tables related to results discussed in \Cref{sec:sae_entanglement}.
The three figures below show the probing results; 
\Cref{tab:sae_sweep} is the tabular form, with two additional quantities: how many sparse encoding features die at each sparsity level, and how much of
the latent the sparse code reconstructs. Higher reconstruction quality means the sparse code is more faithful to the encoder's latent. The number of dead features reflects the sparsity attained; the many dead features for AdaWorld and Olaf-World should be read against the low rank of the original latents (\Cref{app:pca}). VideoFlexTok has no dead features from $k \geq 8$, but its reconstruction stays below that of the LAMs (which reach explained variance 1.0), possibly because the $32\times6$ truncation discards information. \Cref{tab:sae_corr_fisher} gives the per-feature
correlation and Fisher scores behind \Cref{fig:fisher_lams} and the VideoFlexTok
statements above.

\begin{table}[H]
\caption{SAE sweep on Retro: dead features, reconstruction (explained variance) and linear/MLP accuracy for action and game, per top-$k$ and for the raw latent. The \emph{raw} rows use a different probe architecture from \Cref{tab:probes} (Adam, 50 epochs, depths 0 and 3, so ``MLP'' is MLP-3), and the SAE rows were fitted at fixed frame spacing (\Cref{app:pairrule}); comparisons should therefore be read within this table, where raw and SAE rows share probe and samples.}
\label{tab:sae_sweep}
\centering
\footnotesize
\begin{tabular}{llrrrrrr}
\toprule
Encoder & $k$ & dead & expl.\ var. & action lin. & action MLP & game lin. & game MLP \\
\midrule
\multicolumn{8}{l}{\textit{AdaWorld} --- dictionary 256 over 32-d, 604{,}194 samples} \\
& 1  & 248 & 0.939 & 0.369 & 0.370 & 0.044 & 0.093 \\
& 2  & 243 & 0.988 & 0.373 & 0.382 & 0.069 & 0.198 \\
& 4  & 236 & 0.999 & 0.375 & 0.419 & 0.132 & 0.442 \\
& 8  & 232 & 1.000 & 0.376 & 0.521 & 0.580 & 0.889 \\
& 16 & 214 & 1.000 & 0.382 & 0.572 & 0.854 & 0.974 \\
& 32 & 190 & 1.000 & 0.386 & 0.582 & 0.787 & 0.980 \\
& 64 & 168 & 1.000 & 0.383 & 0.561 & 0.670 & 0.974 \\
& raw & --- & --- & 0.381 & 0.582 & 0.704 & 0.981 \\
\midrule
\multicolumn{8}{l}{\textit{Olaf-World} --- dictionary 256 over 32-d} \\
& 1  & 228 & 0.759 & 0.364 & 0.376 & 0.085 & 0.142 \\
& 2  & 205 & 0.912 & 0.379 & 0.415 & 0.220 & 0.364 \\
& 4  & 193 & 0.957 & 0.394 & 0.500 & 0.476 & 0.696 \\
& 8  & 201 & 0.985 & 0.400 & 0.568 & 0.714 & 0.910 \\
& 16 & 195 & 0.997 & 0.401 & 0.609 & 0.885 & 0.973 \\
& 32 & 193 & 1.000 & 0.408 & 0.632 & 0.926 & 0.983 \\
& 64 & 179 & 1.000 & 0.406 & 0.614 & 0.871 & 0.981 \\
& raw & --- & --- & 0.402 & 0.621 & 0.810 & 0.984 \\
\midrule
\multicolumn{8}{l}{\textit{VideoFlexTok} --- dictionary 512 over 192-d ($32\times6$), 447{,}587 samples} \\
& 1  & 277 & 0.542 & 0.332 & 0.408 & 0.943 & 0.955 \\
& 2  & 3 & 0.657 & 0.436 & 0.542 & 0.986 & 0.986 \\
& 4  & 4 & 0.695 & 0.469 & 0.605 & 0.987 & 0.987 \\
& 8  & 0 & 0.741 & 0.485 & 0.649 & 0.989 & 0.989 \\
& 16 & 0 & 0.794 & 0.496 & 0.687 & 0.991 & 0.990 \\
& 32 & 0 & 0.858 & 0.501 & 0.709 & 0.991 & 0.991 \\
& 64 & 0 & 0.927 & 0.515 & 0.726 & 0.992 & 0.991 \\
& raw & --- & --- & 0.483 & 0.743 & 0.991 & 0.991 \\
\bottomrule
\end{tabular}

\vspace{0.4em}
{\footnotesize A separate run at $F=12{,}288$ over the full 1536-d latent never recovers its raw reference (0.654 against 0.660 linear, 0.770 against 0.822 MLP). The $32\times6$ truncation, not a sparse bottleneck, is the cause: the two runs' raw references differ by 0.177 linear, and the wider run has under-used features (explained variance 0.781, roughly 7{,}000 of 12{,}288 features dead throughout).}
\end{table}

\begin{table}[H]
\caption{
Per-feature Pearson correlation and Fisher score against game and action labels, on Retro. ``top-10'' is the mean over the ten highest-scoring
features, ``max'' the highest-scoring feature; both are one-vs-rest, maximized over classes.
The \emph{raw} row is the same statistic on the unmodified latent, so it is constant across $k$. The raw game and raw action columns are not directly comparable, as four balanced action classes admit higher one-vs-rest correlations than 193 rare game
classes.}
\label{tab:sae_corr_fisher}
\centering
\footnotesize
\begin{tabular}{llrrrrrrrr}
\toprule
& & \multicolumn{4}{c}{Pearson $|r|$} & \multicolumn{4}{c}{Fisher} \\
\cmidrule(lr){3-6} \cmidrule(lr){7-10}
& & \multicolumn{2}{c}{game} & \multicolumn{2}{c}{action} & \multicolumn{2}{c}{game} & \multicolumn{2}{c}{action} \\
\cmidrule(lr){3-4} \cmidrule(lr){5-6} \cmidrule(lr){7-8} \cmidrule(lr){9-10}
Encoder & $k$ & top-10 & max & top-10 & max & top-10 & max & top-10 & max \\
\midrule
\multicolumn{10}{l}{\textit{AdaWorld} --- dictionary 256 over 32-d} \\
& 1  & 0.115 & 0.234 & 0.063 & 0.232 & 0.16 & 0.71 & 0.011 & 0.057 \\
& 2  & 0.142 & 0.173 & 0.072 & 0.246 & 0.25 & 0.71 & 0.013 & 0.064 \\
& 4  & 0.218 & 0.300 & 0.085 & 0.238 & 0.49 & 0.71 & 0.014 & 0.060 \\
& 8  & 0.250 & 0.418 & 0.075 & 0.218 & 1.16 & 1.60 & 0.010 & 0.050 \\
& 16 & 0.258 & 0.295 & 0.090 & 0.190 & 1.13 & 1.55 & 0.011 & 0.038 \\
& 32 & 0.274 & 0.332 & 0.144 & 0.180 & 0.91 & 1.06 & 0.022 & 0.035 \\
& 64 & 0.202 & 0.359 & 0.165 & 0.181 & 0.92 & 1.25 & 0.029 & 0.035 \\
& raw & 0.163 & 0.179 & 0.138 & 0.210 & 0.76 & 1.05 & 0.026 & 0.069 \\
\midrule
\multicolumn{10}{l}{\textit{Olaf-World} --- dictionary 256 over 32-d} \\
& 1  & 0.410 & 0.694 & 0.060 & 0.253 & 0.45 & 1.01 & 0.009 & 0.068 \\
& 2  & 0.439 & 0.634 & 0.091 & 0.251 & 0.89 & 1.45 & 0.014 & 0.067 \\
& 4  & 0.344 & 0.411 & 0.110 & 0.252 & 1.13 & 2.32 & 0.018 & 0.068 \\
& 8  & 0.322 & 0.803 & 0.153 & 0.257 & 1.33 & 1.96 & 0.029 & 0.071 \\
& 16 & 0.280 & 0.460 & 0.143 & 0.252 & 1.13 & 2.14 & 0.027 & 0.068 \\
& 32 & 0.224 & 0.287 & 0.182 & 0.239 & 0.87 & 1.56 & 0.038 & 0.061 \\
& 64 & 0.231 & 0.301 & 0.162 & 0.211 & 1.08 & 1.51 & 0.030 & 0.047 \\
& raw & 0.168 & 0.231 & 0.140 & 0.215 & 1.03 & 1.63 & 0.027 & 0.053 \\
\midrule
\multicolumn{10}{l}{\textit{VideoFlexTok} --- dictionary 512 over 192-d} \\
& 1  & 0.999 & 0.999 & 0.050 & 0.061 & 588 & 751 & 0.003 & 0.004 \\
& 2  & 0.999 & 1.000 & 0.089 & 0.113 & 702 & 1294 & 0.009 & 0.015 \\
& 4  & 0.999 & 1.000 & 0.105 & 0.144 & 895 & 1506 & 0.013 & 0.021 \\
& 8  & 1.000 & 1.000 & 0.114 & 0.149 & 1249 & 2465 & 0.014 & 0.027 \\
& 16 & 1.000 & 1.000 & 0.113 & 0.158 & 1258 & 1786 & 0.014 & 0.026 \\
& 32 & 1.000 & 1.000 & 0.108 & 0.144 & 1126 & 1693 & 0.013 & 0.022 \\
& 64 & 0.999 & 1.000 & 0.114 & 0.295 & 729 & 1231 & 0.018 & 0.095 \\
& raw & 0.211 & 0.325 & 0.109 & 0.339 & 4.16 & 7.01 & 0.020 & 0.132 \\
\bottomrule
\end{tabular}
\end{table}

\section{Q2: decodability in detail}
\label{app:decodability}

\Cref{subsec:within} reports one pooled probe per encoder, trained on all games.

\subsection{Per-game and per-key probing}
\label{app:per-game}

\Cref{tab:probe_summary} fits one probe per Retro game and \Cref{tab:p2p_summary}
does the same on P2P; \Cref{tab:perkey} breaks the pooled P2P numbers out by key.

\begin{table}[h]
\centering
\small
\caption{Per-game probing accuracy summary: 193 independent fits, one per
game, trained and tested only on that game's own samples. Retro action
accuracy, mean over games and min--max range. All cells use per-action frame spacing (\Cref{app:pairrule});
MLP-3 is not reported here because it was not re-fitted at that spacing.}
\label{tab:probe_summary}
\begin{tabular}{lcccccc}
\toprule
& \multicolumn{2}{c}{Linear} & \multicolumn{2}{c}{MLP-1} & \multicolumn{2}{c}{MLP-2} \\
\cmidrule(lr){2-3} \cmidrule(lr){4-5} \cmidrule(lr){6-7}
Model & mean & range & mean & range & mean & range \\
\midrule
AdaWorld & 0.48 & 0.24--1.00 & 0.64 & 0.27--1.00 & 0.70 & 0.26--1.00 \\
Olaf-World & 0.59 & 0.27--1.00 & 0.73 & 0.42--1.00 & 0.76 & 0.43--1.00 \\
VideoFlexTok ($256\times6$) & 0.84 & 0.45--1.00 & 0.84 & 0.41--1.00 & 0.84 & 0.42--1.00 \\
VideoFlexTok ($32\times6$) & 0.73 & 0.36--1.00 & 0.78 & 0.42--1.00 & 0.78 & 0.41--1.00 \\
\bottomrule
\end{tabular}
\end{table}

\begin{table}[h]
\centering
\small
\caption{Aggregate P2P probing performance, \emph{averaged over the 15
environments}. For this reason, the exact-match column does not match the pooled
figures of \Cref{tab:probes} (0.51 against 26.0\%, 0.59 against 43.9\%): a mean
over games weights a 441-sample game equally with a 264{,}206-sample one. Hamming loss
is over the 10 binary key decisions; a predictor that always answers ``key not
held'' scores $0.13$, which is why the exact-match column is the informative
one.}
\label{tab:p2p_summary}
\begin{tabular}{lcccccc}
\toprule
& \multicolumn{3}{c}{Exact match} & \multicolumn{3}{c}{Hamming loss} \\
\cmidrule(lr){2-4} \cmidrule(lr){5-7}
Model & Linear & MLP-1 & MLP-3 & Linear & MLP-1 & MLP-3 \\
\midrule
AdaWorld   & 0.51 & 0.61 & 0.66 & 0.07 & 0.05 & 0.05 \\
Olaf-World & 0.59 & 0.68 & 0.71 & 0.06 & 0.04 & 0.04 \\
\bottomrule
\end{tabular}
\end{table}

\begin{table}[h]
\caption{Per-key F1 on P2P, linear and MLP-2 probes (199{,}944 held-out frame
pairs).}
\label{tab:perkey}
\centering
\small
\begin{tabular}{lcccc}
\toprule
& \multicolumn{2}{c}{AdaWorld} & \multicolumn{2}{c}{Olaf-World} \\
\cmidrule(lr){2-3} \cmidrule(lr){4-5}
Key & Linear & MLP-2 & Linear & MLP-2 \\
\midrule
\texttt{w} & 0.667 & 0.826 & 0.736 & 0.873 \\
\texttt{d} & 0.186 & 0.604 & 0.483 & 0.704 \\
\texttt{a} & 0.168 & 0.599 & 0.441 & 0.693 \\
\texttt{none} & 0.477 & 0.799 & 0.752 & 0.829 \\
\texttt{LeftArrow} & 0.223 & 0.633 & 0.567 & 0.704 \\
\texttt{RightArrow} & 0.344 & 0.663 & 0.572 & 0.717 \\
\texttt{s} & 0.165 & 0.485 & 0.371 & 0.602 \\
\texttt{LeftShift} & 0.000 & 0.158 & 0.002 & 0.249 \\
\texttt{UpArrow} & 0.029 & 0.759 & 0.415 & 0.837 \\
\texttt{f} & 0.000 & 0.017 & 0.000 & 0.064 \\
\bottomrule
\end{tabular}
\end{table}

These tables add two readings to \Cref{subsec:within}. First, Olaf-World is ahead of AdaWorld
on both corpora and at every depth, a comparison the pooled numbers cannot make because
each shows only one corpus. Second, the depth effect is encoder-specific: on the
two LAMs a linear probe falls 0.17--0.22 short of MLP-2, while on
VideoFlexTok the linear probe is already at its ceiling and depth buys nothing,
since its per-game representations are separable without a nonlinearity.

\subsection{The VideoFlexTok token-prefix sweep}
\label{subsec:vft_sweep}

VideoFlexTok's action latent is 256 FSQ tokens $\times$ 6 channels laid out
token-major, so a prefix of the 1536-d vector is exactly a prefix of the token
sequence. We probe six prefix lengths
(8/16/32/64/128/256 tokens).

\Cref{tab:vft_probes} shows that action and game accuracy separate almost
immediately. \Cref{tab:vft_structure} shows that the Fisher jump between the two
VideoFlexTok columns of \Cref{tab:fisher} comes from a single coordinate. \Cref{tab:vft_entangle} shows the entanglement ratio of
\Cref{tab:fisher} falling monotonically with width, and
\Cref{tab:vft_pergame} extends the per-game summary of
\Cref{tab:probe_summary} along the same ladder.

\begin{table}[H]
\caption{Action and game probe accuracy (\%) along the VideoFlexTok token
prefix, on Retro. Game identity is already at 98.6\% from 8 tokens
and saturates; action accuracy keeps improving up to 256. The
$32\times6$ truncation costs 17.5 points of linear action accuracy and 9.0
points at MLP-2.}
\label{tab:vft_probes}
\centering
\small
\begin{tabular}{rrcccccc}
\toprule
& & \multicolumn{4}{c}{action accuracy} & \multicolumn{2}{c}{game accuracy} \\
\cmidrule(lr){3-6} \cmidrule(lr){7-8}
tokens & dims & linear & MLP-1 & MLP-2 & MLP-3 & linear & MLP-2 \\
\midrule
8   & 48   & 43.7 & 63.5 & 67.8 & 68.2 & 98.6 & 99.0 \\
16  & 96   & 46.2 & 67.6 & 70.4 & 71.1 & 99.1 & 99.1 \\
32  & 192  & 48.1 & 71.8 & 73.4 & 74.6 & 99.1 & 99.2 \\
64  & 384  & 55.9 & 76.4 & 77.4 & 78.0 & 99.1 & 99.2 \\
128 & 768  & 60.2 & 79.7 & 80.4 & 80.6 & 99.1 & 99.2 \\
256 & 1536 & 65.6 & 81.9 & 82.4 & 82.2 & 99.2 & 99.2 \\
\bottomrule
\end{tabular}

\vspace{0.4em}

\end{table}

\begin{table}[H]
\caption{PCA rank and Fisher along the token prefix. No
prefix shows the low-rank collapse the two 32-d LAMs show in \Cref{tab:pca}: even
8 tokens need 27 of 48 components for 80\% of variance. The key result is the Fisher column:
the best single dimension is coordinate~2 with score 0.132 at
\emph{every} prefix up to 128 tokens, and only the full latent finds a better
one (dimension 1370). The 0.13~$\to$~0.40 jump
between the two VideoFlexTok Fisher entries therefore comes from one coordinate in the
last eighth of the token sequence, which the $32\times6$ truncation discards
entirely.}
\label{tab:vft_structure}
\centering
\small
\begin{tabular}{rrcrrrrr}
\toprule
& & & \multicolumn{3}{c}{components for} & \multicolumn{2}{c}{Fisher} \\
\cmidrule(lr){4-6} \cmidrule(lr){7-8}
tokens & dims & PC1 (\%) & 80\% & 95\% & 99\% & dim & score \\
\midrule
8   & 48   & 6.35 & 27  & 40  & 46   & 2    & 0.132 \\
16  & 96   & 4.03 & 51  & 77  & 90   & 2    & 0.132 \\
32  & 192  & 2.70 & 97  & 153 & 180  & 2    & 0.132 \\
64  & 384  & 1.91 & 180 & 297 & 358  & 2    & 0.132 \\
128 & 768  & 1.63 & 315 & 570 & 705  & 2    & 0.132 \\
256 & 1536 & 1.54 & 457 & 913 & 1218 & 1370 & 0.401 \\
\bottomrule
\end{tabular}

\vspace{0.4em}
{\footnotesize The 80\%-of-variance fraction falls with width (56\%, 53\%,
51\%, 47\%, 41\%, 30\% of available components), so longer prefixes are
progressively more redundant, but never low-rank.}
\end{table}

\begin{table}[H]
\caption{Entanglement along the token prefix. Both raw distances grow roughly six-fold
across the ladder, as expected from adding dimensions, but they grow at
different rates: the ratio falls monotonically from 1.72 to 1.38. The 1.38 of
\Cref{tab:fisher} is thus the \emph{least} game-dominated point on the
axis, and the $32\times6$ truncation is measurably worse (1.48): truncating
VideoFlexTok does not merely lose action accuracy, it makes the latent more
game-entangled.}
\label{tab:vft_entangle}
\centering
\small
\begin{tabular}{rrccc}
\toprule
tokens & dims & same A, diff G & diff A, same G & ratio \\
\midrule
8   & 48   & 5.28  & 3.07  & 1.72 \\
16  & 96   & 7.87  & 4.97  & 1.58 \\
32  & 192  & 11.58 & 7.84  & 1.48 \\
64  & 384  & 16.64 & 11.89 & 1.40 \\
128 & 768  & 23.68 & 17.15 & 1.38 \\
256 & 1536 & 30.66 & 22.26 & 1.38 \\
\bottomrule
\end{tabular}
\end{table}

\begin{table}[H]
\caption{Per-game probing along the token prefix, mean over 193 games with the
min--max range.
Depth and width are substitutes here: at 8 tokens a 3-hidden-layer probe buys
$+8$ points over linear, but at 256 tokens only $+0.1$. The pooled numbers of
\Cref{tab:vft_probes} hide how uneven this is: the worst game never rises
above 45\% at any width or depth, so the ladder's gains are concentrated in
games that were already separable.}
\label{tab:vft_pergame}
\centering
\footnotesize
\begin{tabular}{rrcccccc}
\toprule
& & \multicolumn{2}{c}{linear} & \multicolumn{2}{c}{MLP-1} & \multicolumn{2}{c}{MLP-3} \\
\cmidrule(lr){3-4} \cmidrule(lr){5-6} \cmidrule(lr){7-8}
tokens & dims & mean & range & mean & range & mean & range \\
\midrule
8   & 48   & 0.63 & 0.30--0.95 & 0.70 & 0.38--1.00 & 0.71 & 0.37--1.00 \\
16  & 96   & 0.68 & 0.32--0.97 & 0.75 & 0.37--1.00 & 0.75 & 0.35--1.00 \\
32  & 192  & 0.73 & 0.36--1.00 & 0.78 & 0.42--1.00 & 0.78 & 0.40--1.00 \\
64  & 384  & 0.78 & 0.40--1.00 & 0.81 & 0.42--1.00 & 0.81 & 0.41--1.00 \\
128 & 768  & 0.82 & 0.41--1.00 & 0.83 & 0.43--1.00 & 0.83 & 0.42--1.00 \\
256 & 1536 & 0.84 & 0.45--1.00 & 0.84 & 0.42--1.00 & 0.84 & 0.41--1.00 \\
\bottomrule
\end{tabular}
\end{table}

\section{Latent geometry, projections, and visual content}
\label{app:geometry}

This section collects the analyses that characterize the latent spaces: their
principal-component structure, their Fisher and entanglement geometry, their
t-SNE and UMAP projections, and how much visual content decodes from them.
None of these analyses directly answers a level of Q1--Q3, but they support our findings and our interpretation of the probing results.

\subsection{Principal component structure}
\label{app:pca}

\begin{figure}[h]
    \centering
    \includegraphics[width=0.95\textwidth]{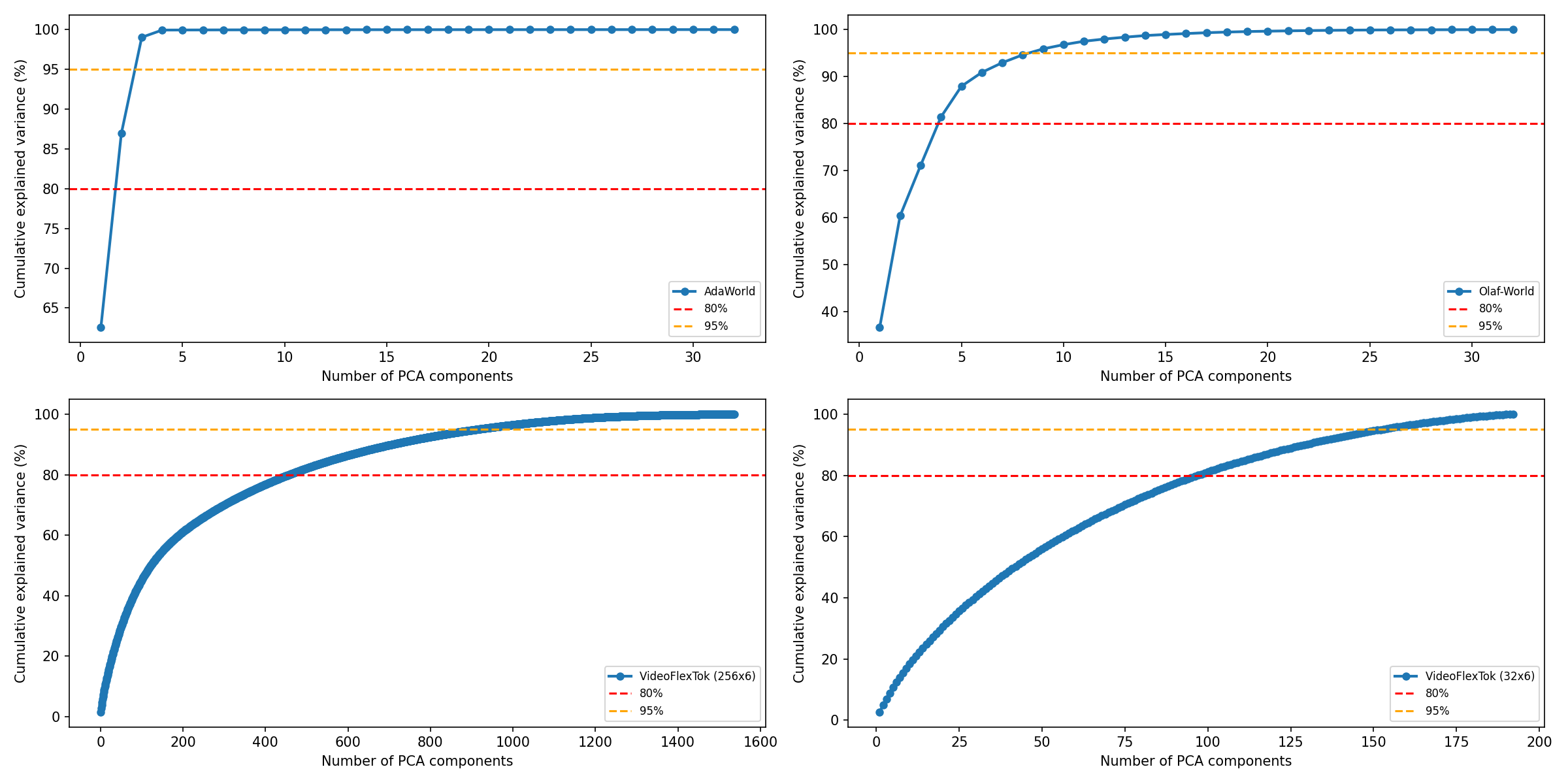}
    \caption{Cumulative PCA explained variance across latent representations: (a) AdaWorld, (b) Olaf-World, (c) VideoFlexTok, (d) VideoFlexTok ($32 \times 6$).}
    \label{fig:pca}
\end{figure}

\Cref{subsec:present} reads the Retro low-rank result off the component counts;
\Cref{tab:pca} and \Cref{fig:pca} give the underlying curves and extend them to
P2P. The collapse is a property of the encoder rather than of the corpus: four
components exhaust AdaWorld on \emph{both} corpora, and Olaf-World is less
degenerate but still low-rank on both. VideoFlexTok shows no such collapse:
30\% of its 1536 ($256\times6$) components are needed for 80\% of variance, and
the $32\times6$ truncation preserves that high-rank structure at $\sim$51\%
(\Cref{tab:vft_structure}). PCA projections colored by action show action classes
occupying overlapping regions of one subspace rather than separable clusters.

\begin{table}[h]
\caption{Cumulative explained variance (\%) from PCA.}
\label{tab:pca}
\centering
\small
\begin{tabular}{lcccc}
\toprule
& PC1 & PC1--2 & PC1--3 & PC1--4 \\
\midrule
AdaWorld (P2P) & 67.2 & 82.0 & 92.4 & 99.96 \\
Olaf-World (P2P) & 38.1 & 56.0 & 69.2 & 78.1 \\
\midrule
AdaWorld (Retro) & 62.6 & 86.9 & 99.0 & 99.9 \\
Olaf-World (Retro) & 36.6 & 60.3 & 71.0 & 81.4 \\
VideoFlexTok (Retro, $256\times6$) & 1.5 & 2.7 & 3.9 & 4.8 \\
\bottomrule
\end{tabular}
\end{table}

\subsection{Fisher discriminant and the entanglement test}

No encoder's best latent coordinate comes close to the threshold of 1.0 at which
between-class and within-class variance would be comparable (\Cref{tab:fisher}).
The two LAMs are an order of magnitude below it on Retro, even though
\texttt{right}, \texttt{left}, \texttt{crouch} and \texttt{jump} each have a
direct visual consequence: what differs across games is not the action but its
pixel signature, and an axis-aligned statistic pooled over 193 games cannot see a
signal realized differently in each. VideoFlexTok scores several times higher and
still stays under 1.

\begin{table}[h]
\caption{Latent geometry: Fisher discriminant and the
entanglement test. Fisher is over action classes. The entanglement block
is measured on one fixed pair set per corpus, under per-action frame spacing
on Retro (\Cref{app:pairrule}); its raw distances are comparable
down a column but not across encoders of different width, whereas the ratio is
scale-free. Ratio $<$ 1.0 indicates action alignment across games, $>$ 1.0
game-identity dominance.}
\label{tab:fisher}
\centering
\small
\begin{tabular}{lccccc}
\toprule
& \multicolumn{2}{c}{P2P} & \multicolumn{3}{c}{Retro} \\
\cmidrule(lr){2-3} \cmidrule(lr){4-6}
& AdaW. & OlafW. & AdaW. & OlafW. & VideoF. \\
\midrule
Fisher & 0.254 & 0.380 & 0.097 & 0.132 & 0.401 \\
\midrule
Same A, diff G & 1.55 & 2.07 & 0.95 & 1.44 & 30.66 \\
Diff A, same G & 1.55 & 2.22 & 0.80 & 1.07 & 22.26 \\
\textbf{Ratio} & \textbf{1.00} & \textbf{0.93} & \textbf{1.18} & \textbf{1.34}  & \textbf{1.38} \\
\bottomrule
\end{tabular}
\end{table}

Action centroids tell the same story. On P2P they span L2 distances up to 1.07
(AdaWorld) and 1.63 (Olaf-World), the most separated pair in both being
\texttt{none} against a camera movement key. On Retro the six distances between
the four class means span 0.22--0.42 and 0.25--0.43 (\Cref{tab:present}), well
inside the 0.80 and 1.07 that separate two typical samples differing only in
action (row \emph{Diff A, same G} above), so the class means differ little relative to the
sample-to-sample variation. This does not by itself establish whether the classes are linearly separable. VideoFlexTok is omitted here
because a centroid spread is an absolute distance and 1536-d distances are not on
the scale of 32-d ones.

\subsection{Latent projections}
\label{app:latent_vis}

Across both corpora the projections cluster far more strongly by game identity
than by action class, most sharply for VideoFlexTok and least for AdaWorld,
the same ordering as effective dimensionality above. Per-game projections show
heterogeneous action structure: some games give partially separable action
clusters, others substantial overlap.

\subsubsection*{Per-game UMAP}
\label{app:per_game_umap}

\begin{figure}[H]
    \centering
    \begin{minipage}[b]{0.42\textwidth}\centering
        \includegraphics[width=\textwidth]{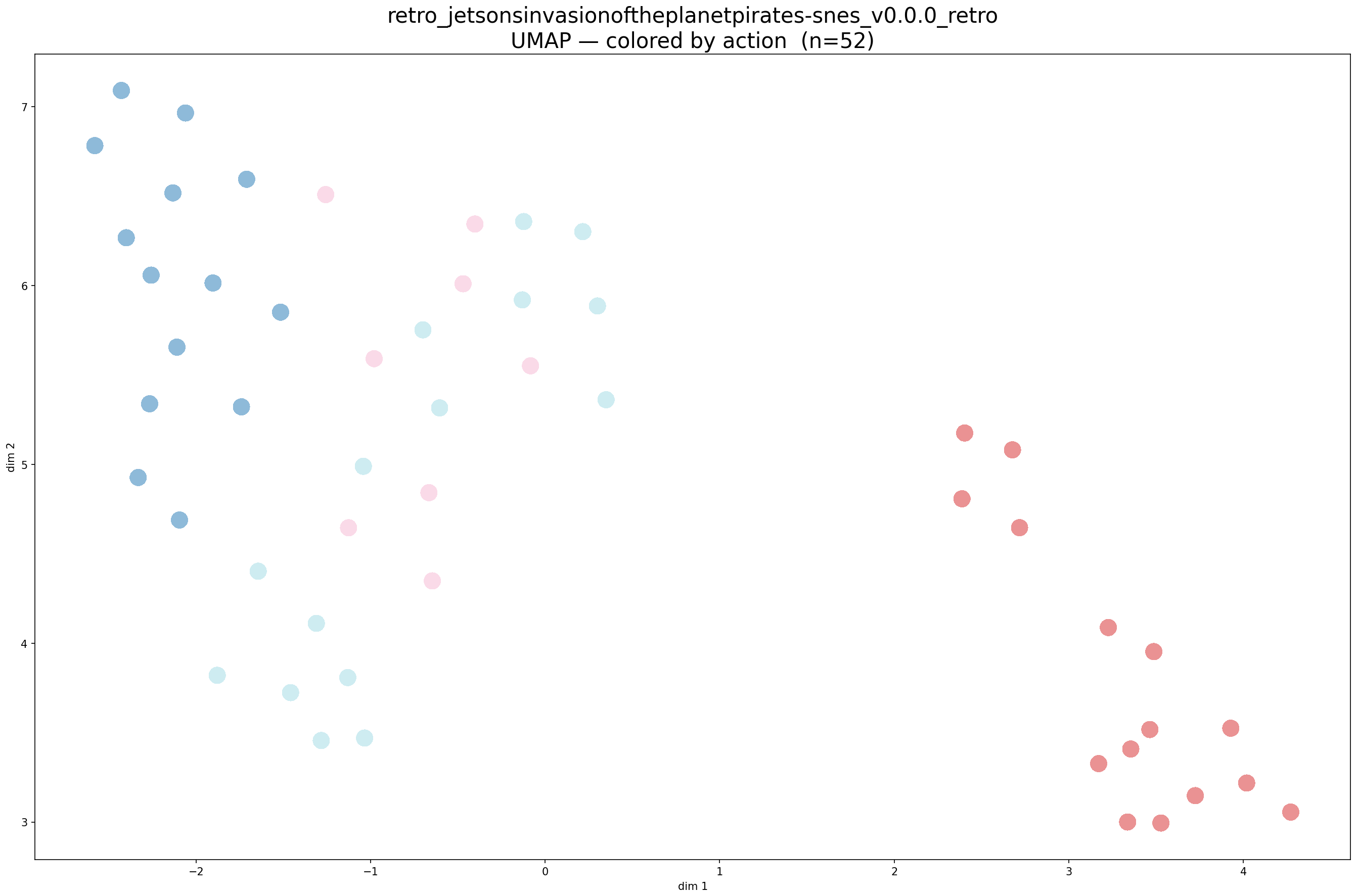}
        \caption*{\footnotesize (a) Some clustering (game 82)}
    \end{minipage}%
    \hspace{0.012\textwidth}%
    \begin{minipage}[b]{0.42\textwidth}\centering
        \includegraphics[width=\textwidth]{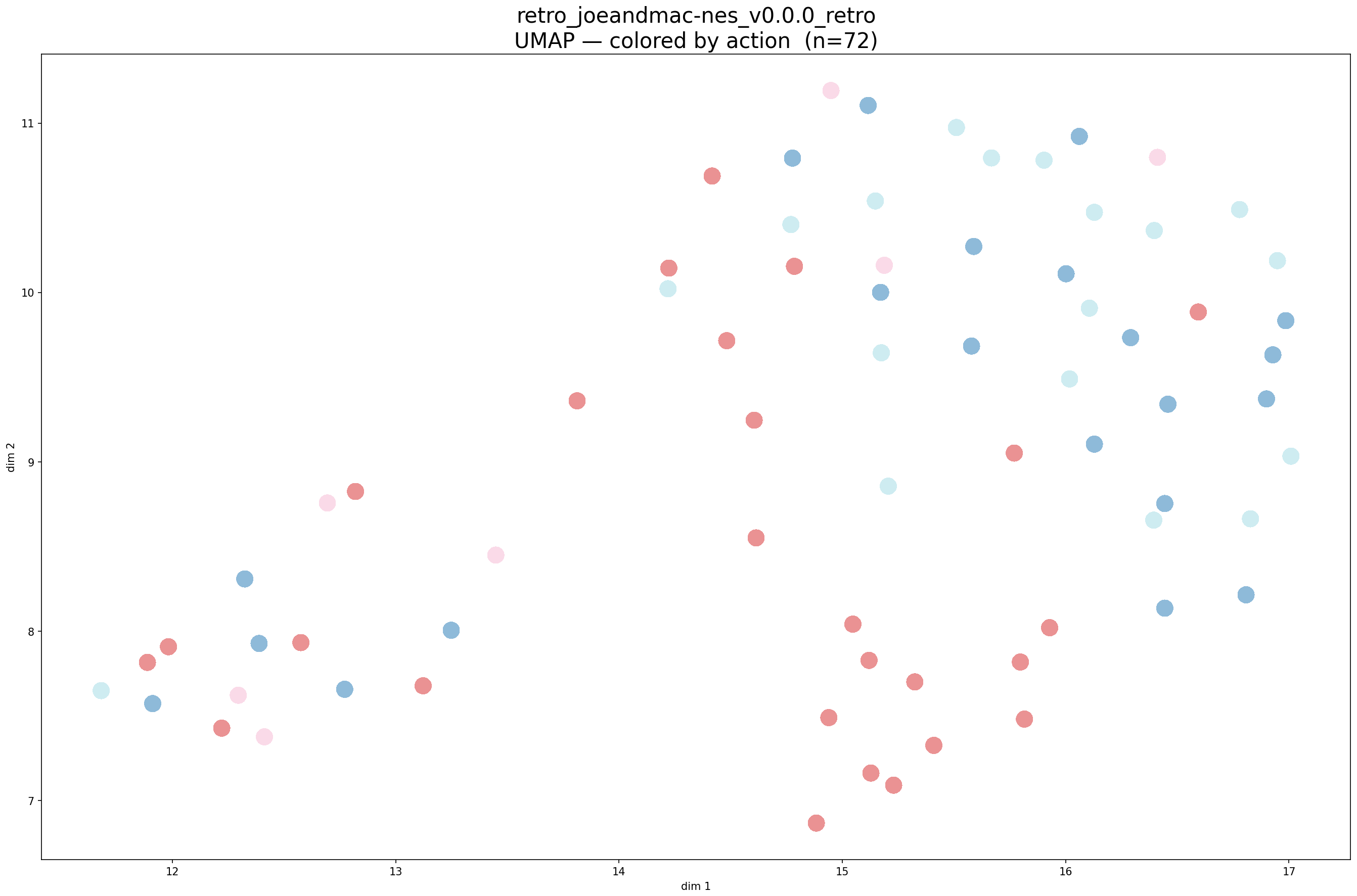}
        \caption*{\footnotesize (b) No clustering (game 83)}
    \end{minipage}%
    \hspace{0.012\textwidth}%
    \begin{minipage}[b]{0.13\textwidth}\centering
        \includegraphics[width=0.70in]{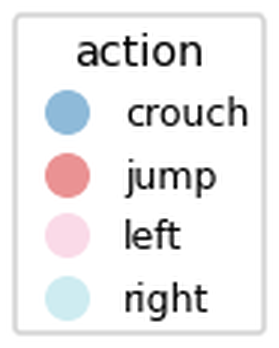}\vspace{0.58in}
    \end{minipage}

    \caption{Per-game UMAP visualizations of VideoFlexTok, colored by action: (a) \texttt{jetsonsinvasionoftheplanetpirates-snes}, (b) \texttt{joeandmac-nes}.}
    \label{fig:per_game_umap}
\end{figure}

\Cref{fig:per_game_umap} shows a UMAP visualization colored by action for two different games (82 and 83). For game 82 the actions form some clusters: jump is cleanly separated and crouch occupies its own region, with left and right interleaved in between; for game 83 no clustering is visible.

\subsubsection*{Global projections}
\label{app:tsne_umap}

\begin{figure}[H]
    \centering
    \begin{minipage}[b]{0.28\textwidth}\centering
        \includegraphics[width=\textwidth]{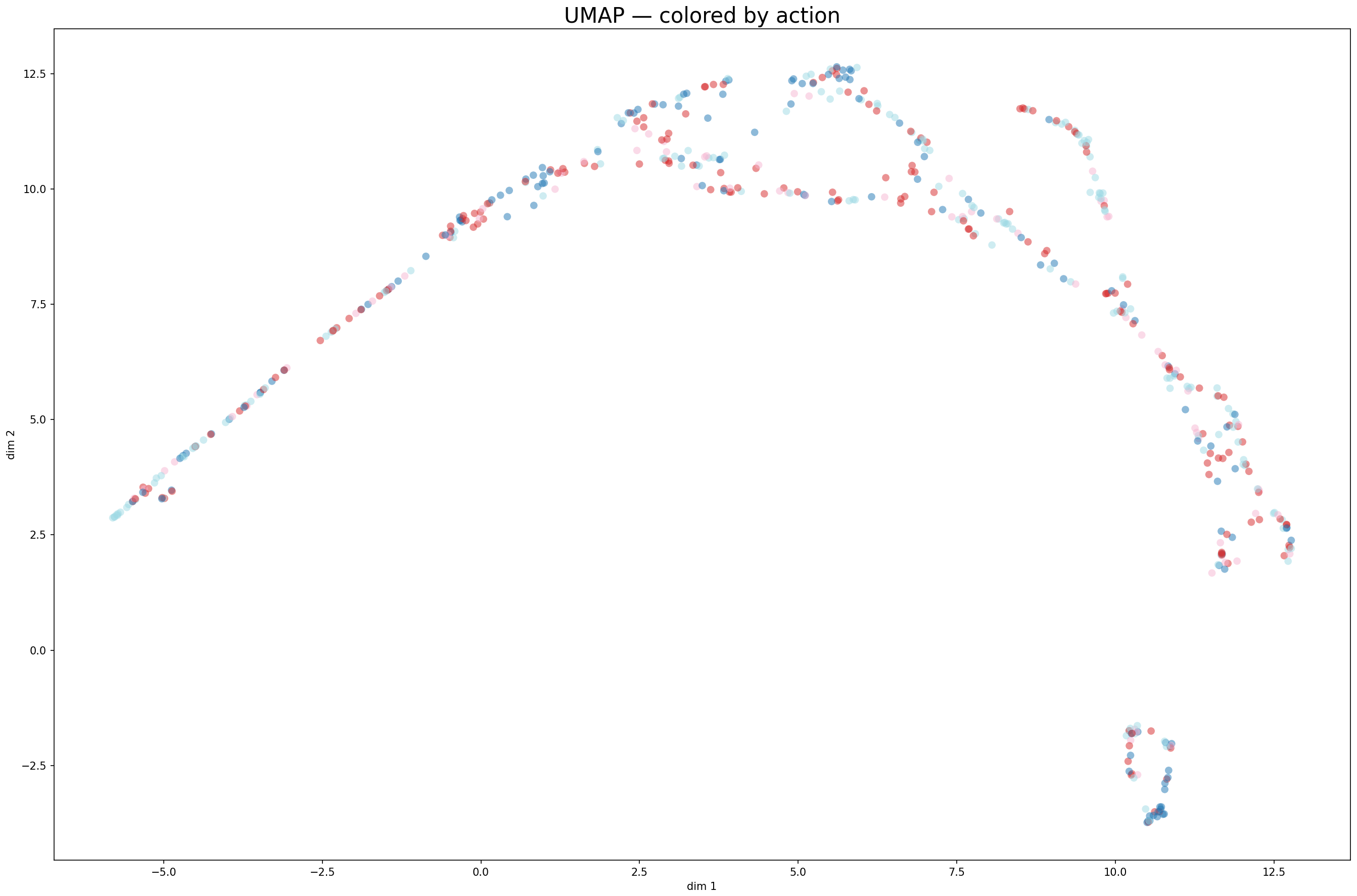}
        \caption*{\footnotesize (a) AdaWorld, action}
    \end{minipage}%
    \hspace{0.01\textwidth}%
    \begin{minipage}[b]{0.28\textwidth}\centering
        \includegraphics[width=\textwidth]{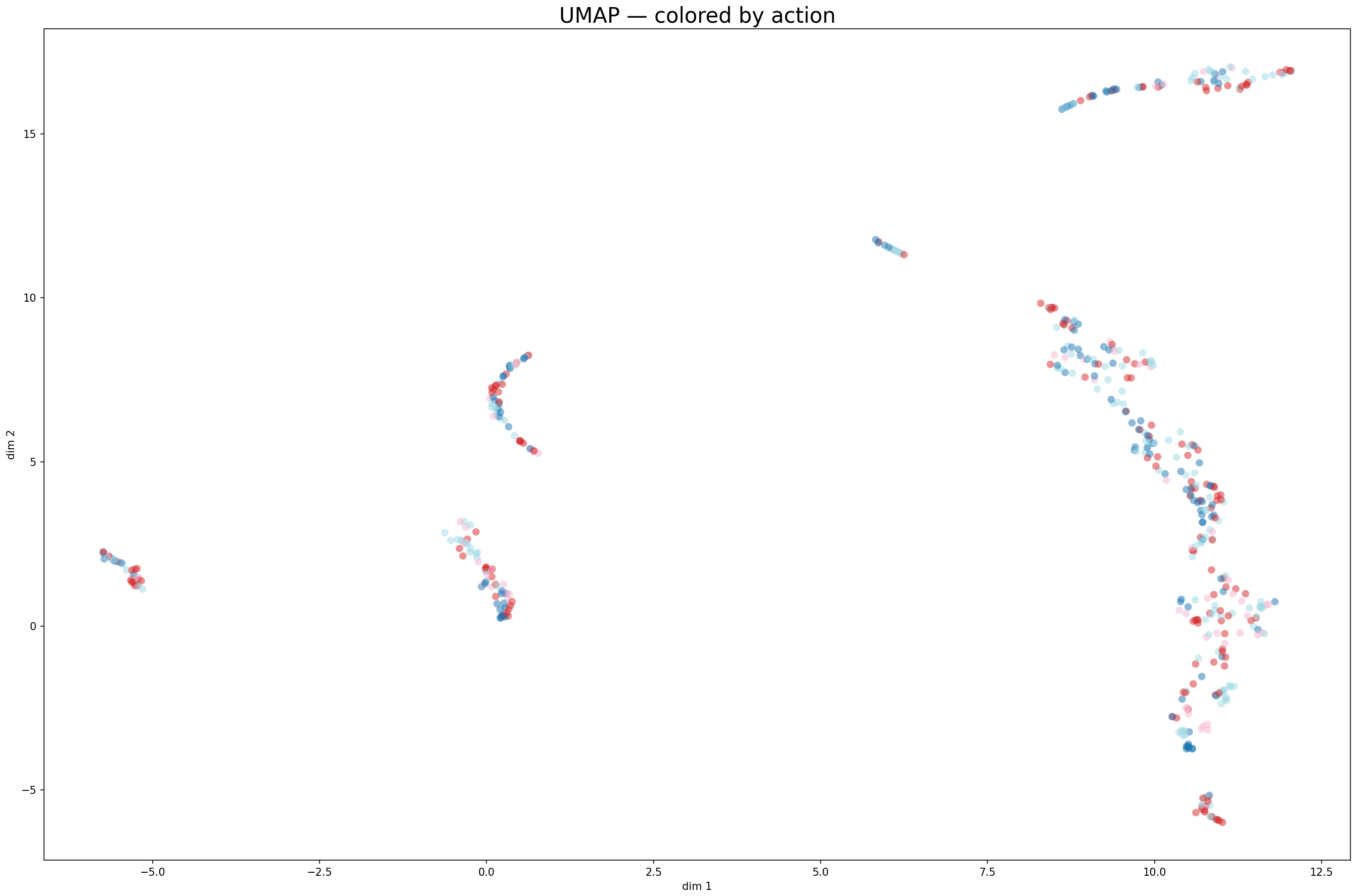}
        \caption*{\footnotesize (b) Olaf-World, action}
    \end{minipage}%
    \hspace{0.01\textwidth}%
    \begin{minipage}[b]{0.28\textwidth}\centering
        \includegraphics[width=\textwidth]{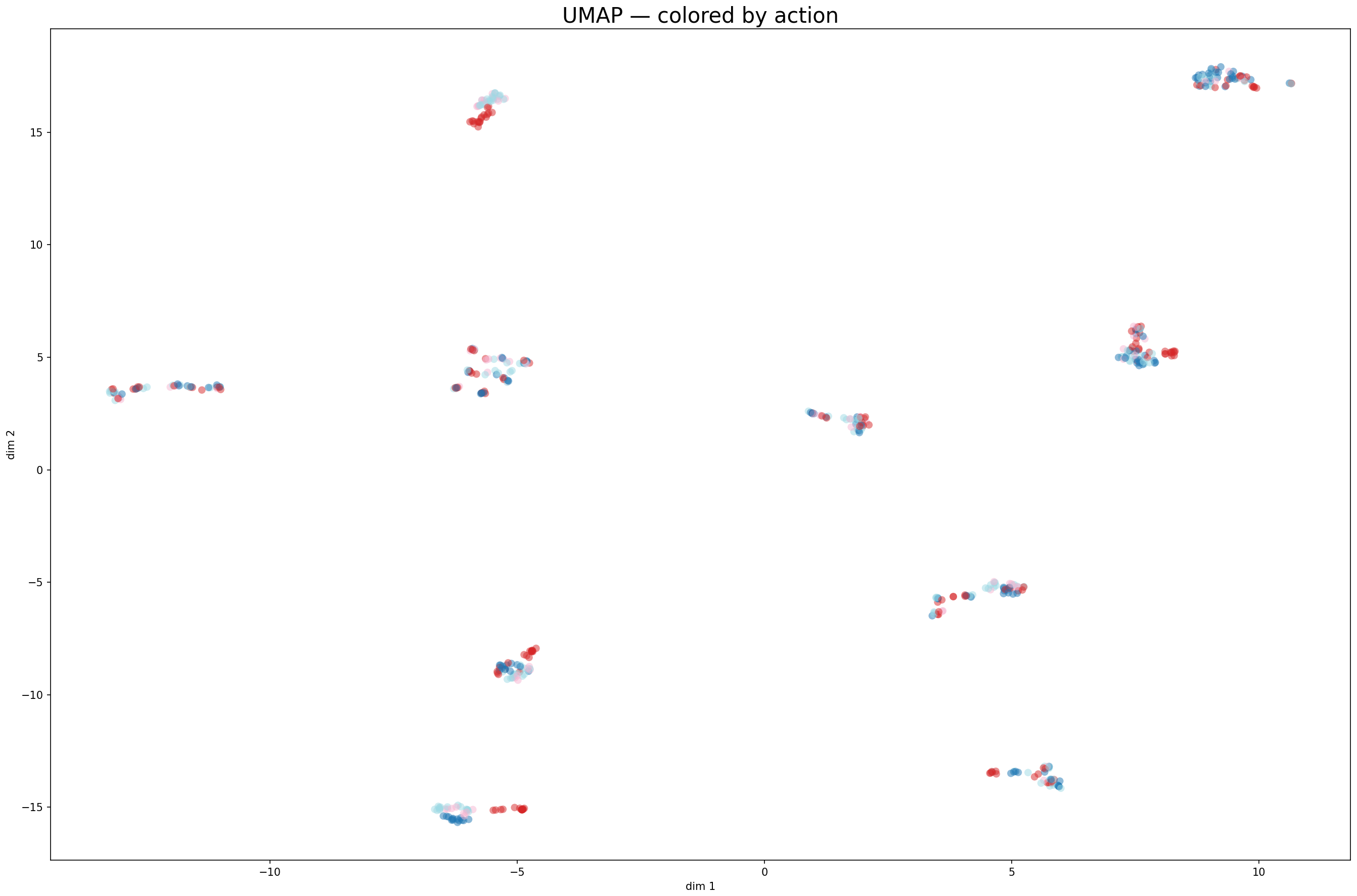}
        \caption*{\footnotesize (c) VideoFlexTok, action}
    \end{minipage}%
    \hspace{0.01\textwidth}%
    \begin{minipage}[b]{0.125\textwidth}\centering
        \includegraphics[width=0.68in]{figures/legend_action_crop.png}\vspace{0.35in}
    \end{minipage}

    \vspace{0.6em}

    \begin{minipage}[b]{0.2575\textwidth}\centering
        \includegraphics[width=\textwidth]{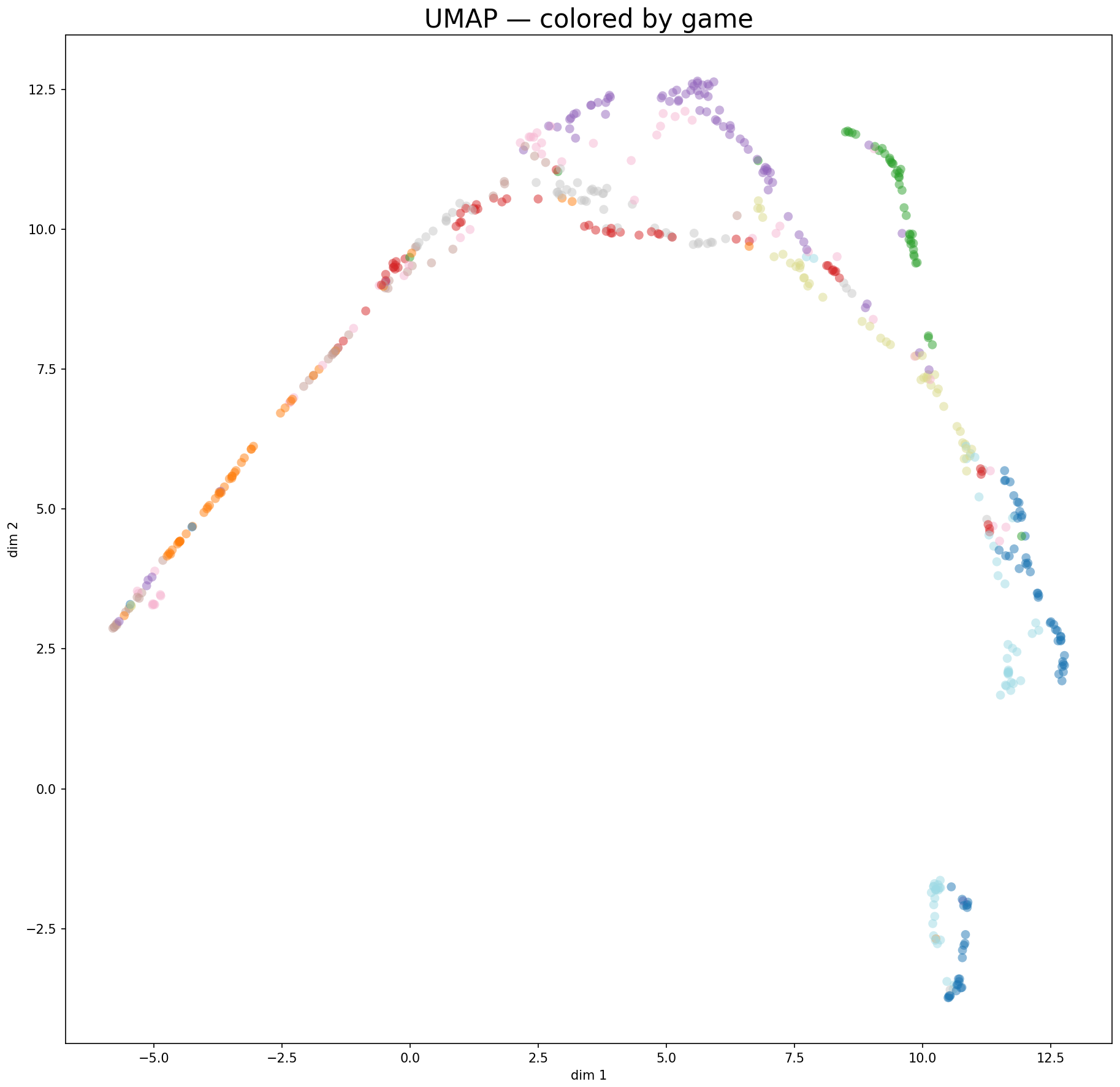}
        \caption*{\footnotesize (d) AdaWorld, game}
    \end{minipage}%
    \hspace{0.006\textwidth}%
    \begin{minipage}[b]{0.2575\textwidth}\centering
        \includegraphics[width=\textwidth]{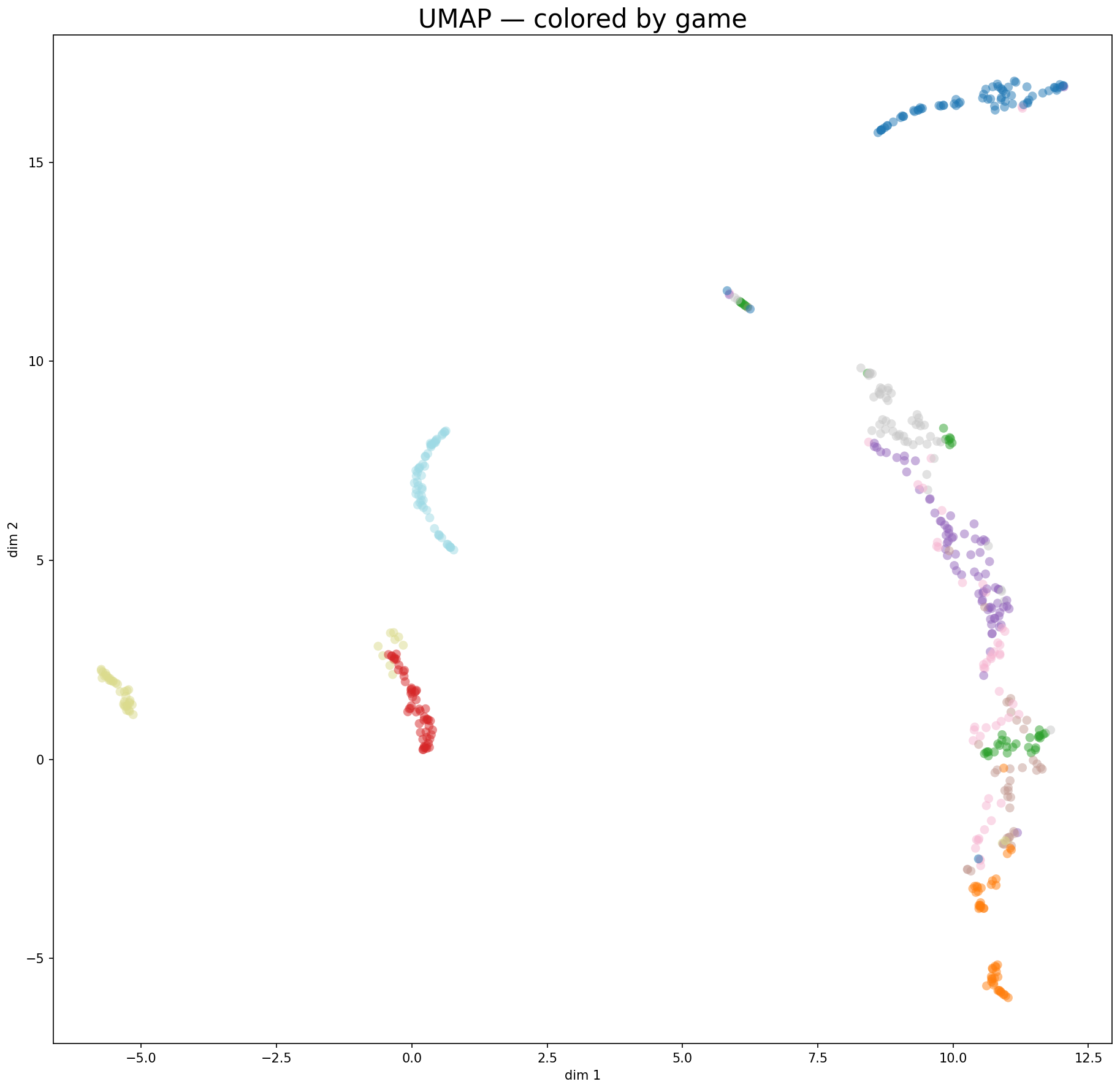}
        \caption*{\footnotesize (e) Olaf-World, game}
    \end{minipage}%
    \hspace{0.006\textwidth}%
    \begin{minipage}[b]{0.2575\textwidth}\centering
        \includegraphics[width=\textwidth]{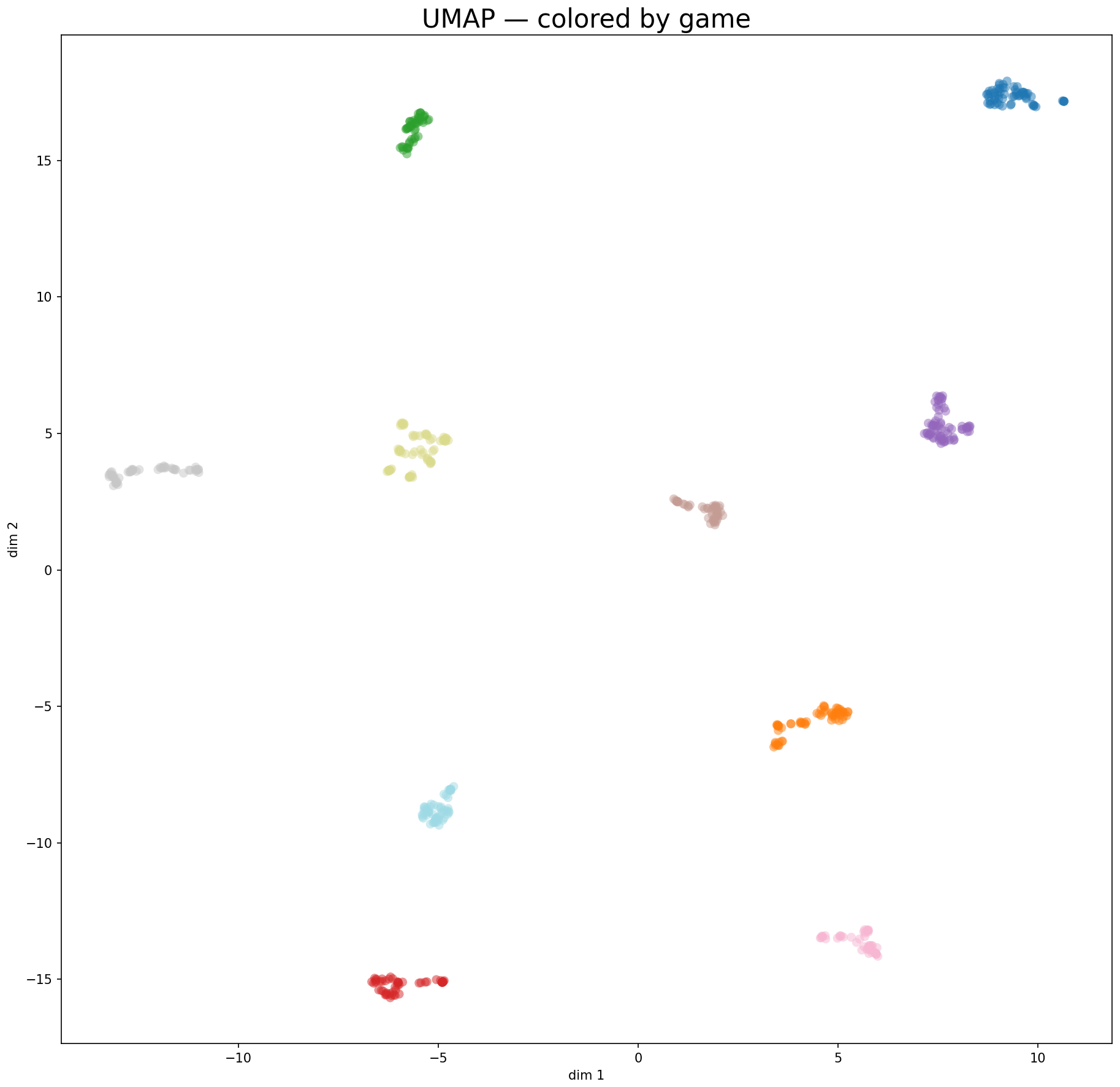}
        \caption*{\footnotesize (f) VideoFlexTok, game}
    \end{minipage}%
    \hspace{0.006\textwidth}%
    \begin{minipage}[b]{0.205\textwidth}\centering
        \includegraphics[width=1.12in]{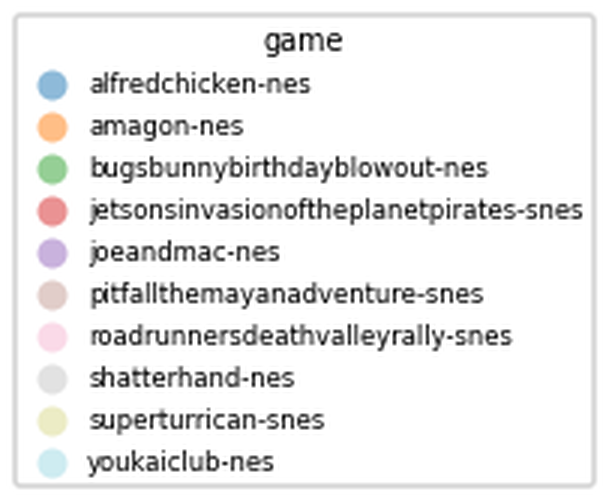}\vspace{0.28in}
    \end{minipage}

    \caption{\textbf{Retro latents cluster by game, not by action.} One UMAP
    embedding per encoder, colored twice: by action class (top) and by game
    identity (bottom). The same structure appears under t-SNE and on P2P.}
    \label{fig:retro_umap_grid}
\end{figure}

\Cref{fig:retro_umap_grid} projects all three encoders' Retro latents with UMAP,
colored once by action and once by game. Every panel is dominated by game
identity: the islands are games, and no action color holds a region of its own
across any of the three. This again matches the effective-dimensionality
ordering above: VideoFlexTok's game clusters are the most compact and
AdaWorld's the least. t-SNE on the same latents, the same projections on P2P, and
the $32\times6$ VideoFlexTok truncation all reproduce this and are not shown;
what the projections cannot show is the within-game structure, which is what
\Cref{fig:umap_game_action} and the per-game fits of \Cref{app:per-game} measure.

\subsection{Visual content prediction}
\label{subsec:visual}

\Cref{tab:visual} decodes color histograms, low-resolution reconstructions and
optical flow from the latents, scored as the ratio of a random-input decoder's
MSE to the latent decoder's. Every cell is above 1, so all three encoders retain
substantial visual information about the frame; the ratios are several times
larger on Retro than on P2P.

\begin{table}[h]
\caption{Visual content prediction from latent vectors.}
\label{tab:visual}
\centering
\small
\begin{tabular}{lccccc}
\toprule
& \multicolumn{2}{c}{P2P} & \multicolumn{3}{c}{Retro} \\
\cmidrule(lr){2-3} \cmidrule(lr){4-6}
& AdaW. & OlafW. & AdaW. & OlafW. & VideoF. \\
\midrule
Color & 2.2$\times$ & 2.2$\times$ & 10.3$\times$ & 11.7$\times$ & 9.6$\times$ \\
Reconst. & 2.6$\times$ & 2.8$\times$ & 8.2$\times$ & 10.5$\times$ & 10.1$\times$\\
Optical flow & 1.7$\times$ & 1.9$\times$ & 2.8$\times$ & 3.1$\times$ & 5.1$\times$ \\
\bottomrule
\end{tabular}
\end{table}



\end{document}